%% file: main.tex
\documentclass[]{style}

\usepackage[toc,page,header]{appendix}
\usepackage{enumitem}
\usepackage{needspace}
\usepackage{hyperref}
\hypersetup{pdftitle={Beyond Trial and Error: A Paradigm Shift toward Reliable Omni-Modal Video Generation}}

\input{resources/packages}
\title{
    \parbox[c][15mm][c]{\linewidth}{\centering\includegraphics[width=.76\linewidth,height=13mm,keepaspectratio]{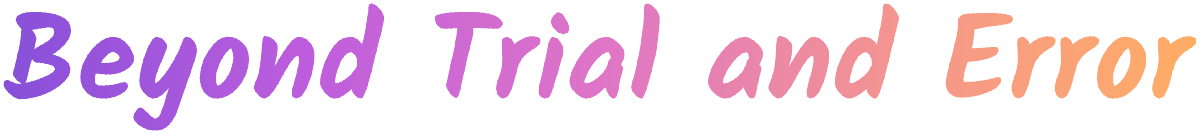}}\par
    \vspace{3mm}
    {\fontsize{14.4}{18}\selectfont\sffamily\bfseries
    \mbox{A Paradigm Shift toward Reliable Omni-Modal Video Generation}\par}
    \vspace{2.5mm}
    \vspace{2mm}
    \vspace{1mm}
}

\contribution{
    {\fontsize{10}{12.5}\fontfamily{qpl}\selectfont\itshape\color{black!80}
    \resizebox{\linewidth}{!}{``True intelligence lies not in the ability to try more, but in the ability to {\color{aisink}\bfseries get it right the first time}.''}}\\[1.5mm]
    \makebox[\linewidth][r]{{\fontsize{9}{11}\selectfont\rmfamily\color{black!72}--- PixVerse-Omni}}
}

\input{sec/0_abstract}

\begin{document}
\maketitle

\clearpage
\noindent\begin{minipage}{\linewidth}
\centering
\includegraphics[width=\linewidth]{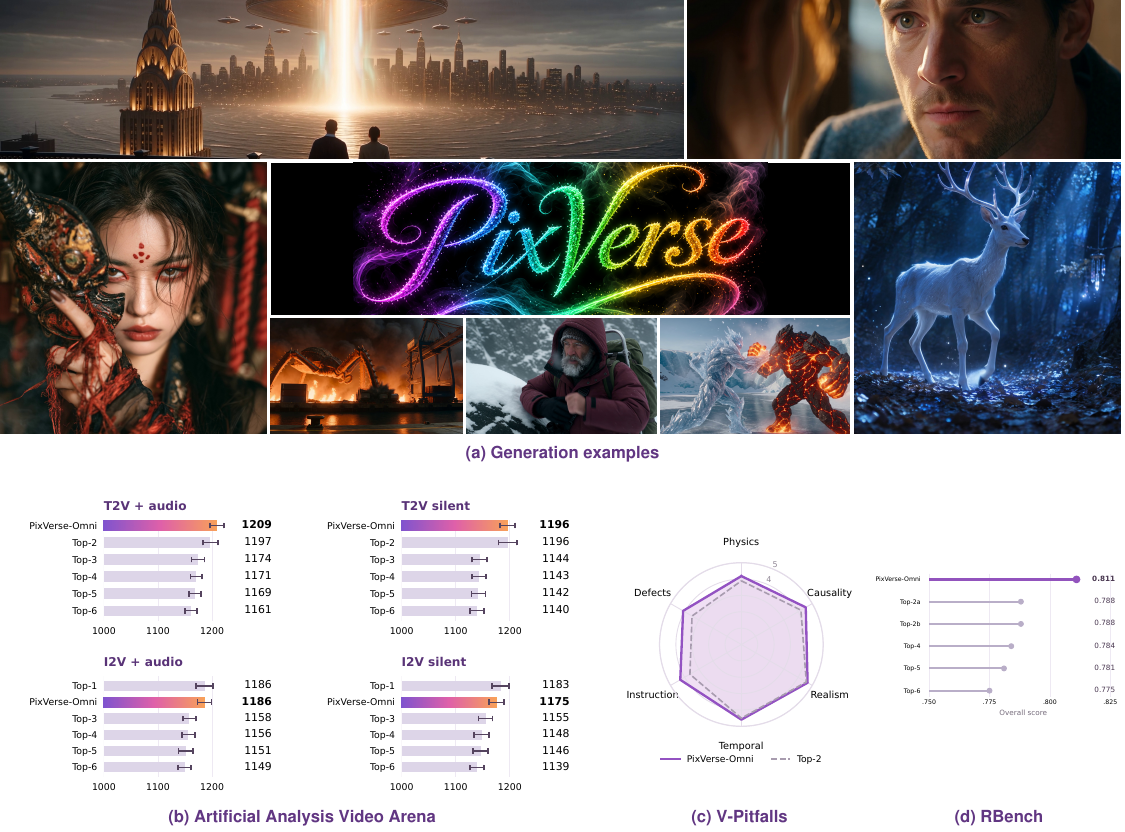}
\captionsetup{labelfont=bf}
\captionof{figure}{\textbf{PixVerse-Omni generation and benchmark results.} Panel (a) presents selected generation examples. PixVerse-Omni ranks first in both text-to-video tracks and in the top two in both image-to-video tracks on Artificial Analysis Video Arena (b), achieves the highest mean scores across all six V-Pitfalls dimensions (c), and obtains the highest reported RBench overall score (d).}
\label{fig:teaser}
\end{minipage}\par

\setcounter{secnumdepth}{3}

\input{sec/report_intro}

\input{sec/report_framework}

\input{sec/report_evaluation}

\input{sec/report_showcase_v07}

\input{sec/report_discussion}

\input{sec/author_list_new}

\clearpage
\bibliographystyle{plainnat}
\renewcommand{\bibfont}{\footnotesize}
\setlength{\bibsep}{-0.6pt}
\setlength{\bibhang}{0pt}
\setlength\bibindent{0pt}
\bibliography{refs_report}

\clearpage
\appendix

\input{sec/report_comparisons}

\end{document}

%% file: resources/packages.tex
\usepackage{natbib}

\usepackage{CJKutf8}

\usepackage{xargs}

\usepackage{multirow}

\usepackage{cleveref}

\usepackage{amsmath}
\usepackage{dsfont}

\usepackage{svg}

\usepackage{mathrsfs}
\usepackage{adjustbox}
\usepackage{multirow}
\usepackage{multicol}
\usepackage{tcolorbox}
\usepackage{changepage}
\usepackage{enumitem}
\usepackage{graphicx}
\usepackage{amssymb}
\usepackage{xcolor}
\usepackage{float}
\usepackage{multirow}
\usepackage{threeparttable}
\usepackage{graphicx}
\usepackage{subcaption}
\usepackage{algorithm}
\usepackage{algpseudocode}
\usepackage{wrapfig}
\usepackage[table]{xcolor}  %
\usepackage{colortbl}       %
\usepackage{tabularx} %
\usepackage{makecell} %
\usepackage[dvipsnames]{xcolor}

\newcolumntype{g}{>{\columncolor{gray!10}}c} %

\definecolor{catgray}{gray}{0.9}
\definecolor{skyblue}{rgb}{0.53,0.81,0.92} %

\colorlet{skyblue!30}{skyblue!30!white} %

\definecolor{customblue}{RGB}{70,130,180}  %

\newtcolorbox{evolbox}[2][]{%
  enhanced,
  colframe=customblue,
  colback=white,
  coltitle=white,
  rounded corners,
  boxrule=1pt,
  titlerule=0pt,
  toptitle=1mm,
  bottomtitle=1mm,
  fonttitle=\bfseries,
  width=#2\textwidth, %
  #1
}

\usepackage[nohints]{minitoc}
\usepackage{url}

\PassOptionsToPackage{table,xcdraw}{xcolor}
\usepackage{titletoc}
\usepackage{placeins}
\usepackage{pifont}

\definecolor{RowBlue}{HTML}{E9F2FB}
\definecolor{RowRed}{HTML}{F9EAEA}
\definecolor{Top1}{HTML}{50DB4B} %
\definecolor{Top2}{HTML}{A5FFA2} %
\definecolor{Top3}{HTML}{D9FFD9} %
\definecolor{Sub1}{HTML}{EAB8B8}
\definecolor{Sub2}{HTML}{E4E4E4}

\renewcommand{\emph}[1]{\textit{#1}}

%% file: sec/0_abstract.tex
\abstract{
We introduce \textbf{\fontsize{9.8}{12}\selectfont\textcolor{aispurple!100!aispink}{P}\textcolor{aispurple!83!aispink}{i}\textcolor{aispurple!67!aispink}{x}\textcolor{aispurple!50!aispink}{V}\textcolor{aispurple!33!aispink}{e}\textcolor{aispurple!17!aispink}{r}\textcolor{aispurple!0!aispink}{s}\textcolor{aispink!83!aisorange}{e}\textcolor{aispink!67!aisorange}{-}\textcolor{aispink!50!aisorange}{O}\textcolor{aispink!33!aisorange}{m}\textcolor{aispink!17!aisorange}{n}\textcolor{aispink!0!aisorange}{i}}, to the best of our knowledge, the world's first video model to \textbf{natively generate 90-second videos directly at 2K resolution}. A single unified backbone supports text-driven, image-guided, and multimodal reference-based generation and editing without task- or modality-based routing to separate specialist models. To realize this design, we introduce PixVerse Omni-One, a multimodal generative architecture powered by our dedicated computational engine, OmniCore. Across spatiotemporal contexts exceeding one million tokens, Flow-Adaptive Sparse Attention controls which tokens exchange information, while Pix-MoE selects experts for each visual token. A dual-branch design preserves fine local detail and global coherence at up to 99\% video attention sparsity. Progressive multimodal training further develops compositional control, perceptual fidelity, and preference alignment. A co-designed inference stack integrates hardware-native sparse kernels, statistically calibrated NVFP4 expert execution, and overlapped sequence parallelism, reducing serving compute cost by approximately 60\% relative to the full-precision baseline while maintaining audiovisual quality. PixVerse-Omni supports narratives of up to 40 shots with sub-second temporal control, and accepts up to 30 images, 5 video clips, and 5 audio clips as references. These controls combine detailed instruction following, character and product consistency, text rendering, and joint audiovisual generation with multilingual speech for cinematic and commercial creation. On the December 15, 2026 Artificial Analysis public leaderboards, our model, listed as PixVerse V7, ranks first in both text-to-video tracks and among the top two across all four video tracks. We introduce V-Pitfalls to evaluate physical plausibility and causal event progression. PixVerse-Omni ranks first across all six V-Pitfalls dimensions under the three-judge aggregate and achieves the highest overall score in the reported RBench comparison. Extensive qualitative examples illustrate reference composition, editing, and long-form audiovisual creation.
}

%% file: sec/report_intro.tex
\section{Introduction}
\label{sec:introduction}

Video generation has advanced from short text-conditioned clips toward detailed audiovisual scenes with expressive motion and increasingly complex creative control. Early systems such as CogVideo, Make-A-Video, and Imagen Video established influential directions for large-scale text-to-video generation~\citep{hong2022cogvideo,singer2022makeavideo,ho2022imagenvideo}. Latent video diffusion, Stable Video Diffusion, and AnimateDiff further expanded visual quality and practical accessibility~\citep{blattmann2023videoldm,blattmann2023svd,guo2023animatediff}. Subsequent foundation models, including Sora, CogVideoX, HunyuanVideo, and Wan, demonstrated broader scene coverage and stronger generation capabilities~\citep{openai2024sora,yang2024cogvideox,kong2024hunyuan,wan2025}. Recent systems such as Veo~3.1, Runway Gen-4.5, Sora~2, HunyuanVideo~1.5, and Step-Video-T2V continue this progression~\citep{google2026veo31,runway2025gen45,openai2025sora2,hunyuan15_2025,ma2025stepvideo}, bringing generative video into filmmaking, advertising, entertainment, and everyday content creation.

\input{sec/early_architecture}

As these systems enter creative workflows, the input becomes richer than a written description. A filmmaker may provide photographs of a character, a video demonstrating an action, and an audio recording specifying a voice. A commercial may require a product to retain its appearance across new environments, camera movements, and spoken languages. Image animation and motion-control methods such as DynamiCrafter, CameraCtrl, and MotionCtrl provide complementary forms of visual guidance~\citep{xing2023dynamicrafter,he2024cameractrl,wang2023motionctrl}; Movie Gen extends the scope toward personalized generation and instruction-based editing~\citep{polyak2024moviegen}. Seedance~2.0/2.5, Kling~4.0, MiniMax~H3, and SkyReels-V4 reflect the growing importance of reference-based, audiovisual, and interactive creation~\citep{seedance2026,bytedance2026seedance25,kuaishou2026kling4,minimax2026h3,chen2026skyreelsv4}. For reference-guided video generation~\citep{deng2025magref,yuan2025opens2v,liu2025phantom,zhang2026vidus1,zhang2026vidus2}, the central requirement is to combine these controls coherently: preserve the right identity, transfer the intended motion or style, and change only the requested content.

Longer sequences make these requirements more demanding. A convincing opening frame does not ensure that a character remains recognizable, that objects persist, or that an interaction reaches a plausible conclusion. Across multiple shots, changes in viewpoint must remain compatible with the same subjects, environment, and unfolding events. Phenaki, Sora, SkyReels, LongCat-Video, and SANA-Video explore extended generation from different perspectives~\citep{villegas2022phenaki,openai2024sora,chen2025skyreels,longcat2025,sana_video2025}. For practical storytelling, duration must work together with reference fidelity, temporal direction, and high-resolution delivery. Creators need to specify when an action occurs, how a scene transitions, and which elements remain consistent throughout the sequence. The challenge is to sustain an intentional audiovisual narrative over time.

Sound and physical behavior are equally important to that narrative. Dialogue, environmental sounds, and visible actions should describe the same event, while contact, motion, and changes of state should remain plausible. VideoPoet, Ovi, LTX-2, and Kandinsky~6.0 illustrate the broader direction toward integrated audiovisual generation~\citep{kondratyuk2023videopoet,low2025ovi,ltx2_2026,kandinsky6_2026}. Evaluation frameworks such as VBench and VideoPhy also highlight the need to examine temporal behavior and physical consistency alongside visual quality~\citep{huang2023vbench,bansal2024videophy}. These needs motivate PixVerse-Omni: a unified system that brings long-form generation, multimodal reference composition, precise creative control, and audiovisual expression into a common workflow.

We introduce \textbf{PixVerse-Omni}, an omni-modal video foundation model for controllable audiovisual generation and editing. To the best of our knowledge, it is the world's first video model to natively generate \textbf{90-second videos directly at 2K resolution}. All supported capabilities and tasks are realized by a single unified model, without task- or modality-based routing to separate specialist models. The design couples model architecture, progressive training, and efficient execution to address the computational and learning demands of long-form multimodal creation.

PixVerse-Omni uses the PixVerse Omni-One architecture. Its computational engine, OmniCore, combines \textbf{Flow-Adaptive Sparse Attention} and \textbf{Pix-MoE} within a shared generative backbone. The attention mechanism preserves selected fine-grained spatiotemporal interactions alongside a compressed global pathway, while adapting its computation budget along the generation trajectory. Pix-MoE activates token-selected visual experts together with a shared expert pathway, separating total model capacity from per-token computation. A progressive training recipe develops multimodal priors through pre-training, strengthens reference-conditioned composition through continued training, and refines quality and alignment through supervised fine-tuning and reinforcement learning. These model-level choices are paired with hardware-native sparse kernels, statistically calibrated NVFP4 expert execution, and overlapped distributed sequence parallelism. The resulting stack supports contexts exceeding one million tokens, with up to 99\% video attention sparsity, over 90\% effective roofline utilization for core kernels, and approximately 60\% lower serving compute cost relative to the full-precision baseline while maintaining audiovisual quality. These measurements describe distinct aspects of the system, as detailed in Section~\ref{report:sec:efficient-inference}.

The resulting creation capabilities are organized into four areas.

\begin{itemize}[leftmargin=*,itemsep=6pt,topsep=5pt]
    \item {\sffamily\bfseries Native Long-Form Generation and Precise Temporal Control.} PixVerse-Omni can develop a creative brief into an extended audiovisual narrative containing up to 40 shots. Creators can describe successive events, changes in framing, and transitions between scenes with sub-second temporal control. Minute-long video references provide extended context for reference-guided creation. These controls support a narrative that establishes a setting, follows an action, and shows its development across multiple viewpoints. Character identity, recurring objects, and scene relationships connect the shots throughout the sequence.

    \item {\sffamily\bfseries Omni-Modal References, Compositional Generation, and Controllable Editing.} The reference interface supports up to \textbf{30 images, 5 video clips, and 5 audio clips}. An image collection can describe a subject from multiple views or supply a cast, wardrobe, products, and environments. Video and audio references add guidance for performance, motion, camera language, and sound. These inputs can be used independently or combined, allowing different references to govern different aspects of the same output. Generation places the selected subjects and attributes into a new scene; editing applies requested changes to existing footage. The model supports workflows such as composing several characters, bringing a person and a product into the same shot, transferring a visual treatment, and replacing a subject while retaining the source performance or camera movement. Identity and content consistency remain central across these transformations.

    \item {\sffamily\bfseries High-Quality Visual Generation and Real-World Understanding.} PixVerse-Omni follows detailed visual instructions across subjects, actions, attributes, and their relationships, with text-rendering capability for readable words and product-oriented content. Its visual range includes photorealistic scenes and stylized imagery, with control over lighting, color, composition, camera movement, and shot scale. Physical commonsense and world knowledge support the depiction of interactions, causal event sequences, and embodied actions involving people, objects, and their surroundings. Character appearance, product details, natural motion, and expressive performance contribute to the usability of the generated footage. The report presents these behaviors alongside remaining challenges in complex dynamics, object persistence, and long-range spatial consistency.

    \item {\sffamily\bfseries Joint Audiovisual Creation for Multilingual and Production Workflows.} PixVerse-Omni generates sound and video as parts of a common scene. Spoken content, voice references, visible performance, and sound events provide complementary expressive controls; multilingual speech extends these workflows across languages. In PixVerse-Omni, these capabilities combine with the visual interface to support cinematic narratives, e-commerce advertising, stylized entertainment, and user-generated content. A product film can combine a referenced item, controlled camera movement, legible branding, and narration; a character-led story can combine a recurring cast with new scenes and dialogue.
\end{itemize}

Our quantitative evaluation covers human preference, physical and causal reasoning, and embodied interactions. On the December 15, 2026 Artificial Analysis public leaderboards, our model, listed as PixVerse V7, ranks first in both text-to-video tracks and among the top two across all four tracks. PixVerse-Omni also achieves the highest overall score in the reported RBench comparison. We also construct V-Pitfalls, a 300-case benchmark for physical plausibility and causal event progression. Section~\ref{report:sec:evaluation} presents the quantitative results and their evaluation settings. The capability demonstrations then show how multimodal references, temporal direction, visual quality, and audiovisual generation work together in practical creative tasks.

%% file: sec/early_architecture.tex
\begin{figure}[!t]
\centering
\includegraphics[width=\linewidth]{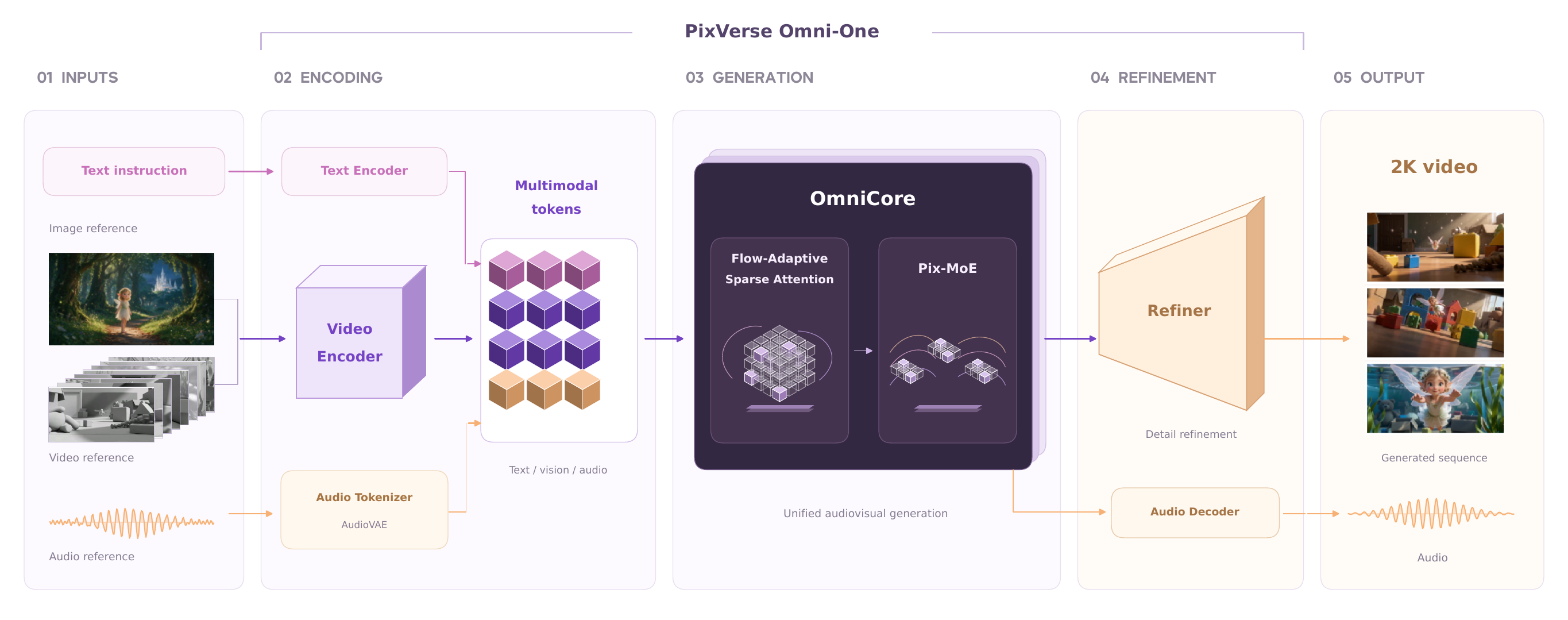}
\caption{\textbf{PixVerse Omni-One architecture.} The Text Encoder, Video Encoder, and audio tokenizer (AudioVAE) map the inputs to a shared token sequence. Colors distinguish modalities. Within the shared backbone, the OmniCore engine combines Flow-Adaptive Sparse Attention with Pix-MoE. A refiner produces the high-resolution video, while a separate decoder reconstructs audio. The insets illustrate reference composition. The 2K label denotes the model's output capability, independent of the resolution of the example frames.}
\label{fig:omni-framework}
\end{figure}

%% file: sec/report_framework.tex
\section{Methodology}
\label{sec:framework}

PixVerse-Omni combines the PixVerse Omni-One architecture, a progressive training recipe, and a hardware-aware execution stack to support controllable long-form audiovisual creation. Its computational engine, OmniCore, couples selective information exchange with conditional expert computation, while staged training develops broad multimodal priors into compositional control and perceptual fidelity. The inference stack translates these architectural choices into efficient execution at extended context lengths and high output resolutions. This section describes how the three components work together, followed by the unified interface they expose to generation and editing tasks.

\subsection{PixVerse Omni-One}
\label{report:sec:architecture}

PixVerse Omni-One is the multimodal generative architecture of PixVerse-Omni (Figure~\ref{fig:omni-framework}). It connects modality-specific encoders to a shared generative backbone powered by OmniCore, our computational engine. For long-form generation and editing, the backbone must retain local detail across distant shots while keeping computation per token manageable. OmniCore makes two complementary decisions. \textbf{Flow-Adaptive Sparse Attention} determines which spatiotemporal blocks exchange information at each generation stage. \textbf{Pix-MoE} selects which experts process each visual token.

\paragraph{\normalfont\textbf{A shared generative backbone for heterogeneous conditions.}}
Text, images, reference videos, and audio are mapped into modality-specific representations before entering the shared backbone. Their roles are complementary: language specifies intent, visual references constrain appearance and scene content, and temporal and acoustic references provide motion and sound context. Generation and editing use this common modeling substrate, allowing heterogeneous conditions to inform the same output rather than routing each task to a separate generator. Rich reference sets and extended outputs can produce spatiotemporal contexts exceeding one million tokens, making the allocation of computation an architectural concern rather than only a deployment optimization.

\paragraph{\normalfont\textbf{Flow-Adaptive Sparse Attention: local precision with global context.}}
Video structure is three-dimensional, but flattening it into a one-dimensional sequence obscures spatial boundaries and temporal neighborhoods. Conversely, aggressively dropping attention connections can discard distributed background information and destabilize scene-wide appearance. OmniCore uses a dual-branch 3D block-sparse design: a fine branch evaluates selected spatiotemporal blocks, while a compressed global branch retains access to broader context. The branches provide complementary pathways for detailed interactions and scene-level information. Attention allocation also follows the generation process. Early, high-noise states require sufficient context to establish composition, subject relationships, and camera trajectories; later states increasingly emphasize local refinement. Flow-time adaptation varies the attention budget along this trajectory, guided by end-to-end audiovisual sensitivity. This design supports up to \textbf{99\% video attention sparsity} while retaining an explicit global information pathway.

\paragraph{\normalfont\textbf{Pix-MoE: conditional capacity at token granularity.}}
Long-context attention determines which information can interact; Pix-MoE determines which expert transformations are applied to visual tokens. Its fine-grained, token-choice structure activates a selected subset of routed experts and combines routed computation with a shared expert pathway. Total expert capacity can therefore grow without requiring every token to traverse every expert. This separation of stored capacity from active computation complements attention sparsity: the two mechanisms address different sources of cost while operating inside the same multimodal backbone. The experts are internal computational components, not independent models assigned to different user-facing tasks.

\paragraph{\normalfont\textbf{Architecture and execution designed together.}}
OmniCore couples structured attention connectivity with conditional expert capacity to support long-form audiovisual generation and editing. A video-refinement stage supports native 2K visual output, and a dedicated audio decoder reconstructs the soundtrack. The execution stack in Section~\ref{report:sec:efficient-inference} maps these architectural choices to hardware-native sparse kernels, selectively calibrated low-precision expert execution, and overlapped distributed processing. The architecture specifies where computation is needed; the execution stack makes that allocation practical at serving scale.

\FloatBarrier

\subsection{Progressive Multimodal Training}
\label{report:sec:training-recipe}

Learning a unified audiovisual generator requires both broad coverage and selective refinement. Diverse observations teach the model what can occur in a scene, but controllable creation additionally requires learning how identities, actions, references, and sound should interact over time. High-fidelity synthesis places a further demand on the training distribution: examples must demonstrate the visual and temporal quality expected at inference. We address these complementary requirements through a staged training recipe that shifts the emphasis from multimodal representation learning, to compositional control, to perceptual refinement, and finally to preference alignment. Pre-training (PT), continued training (CT), supervised fine-tuning (SFT), and reinforcement learning (RL) serve these roles within the same model.

\begin{figure}[!t]
\centering
\includegraphics[width=\linewidth]{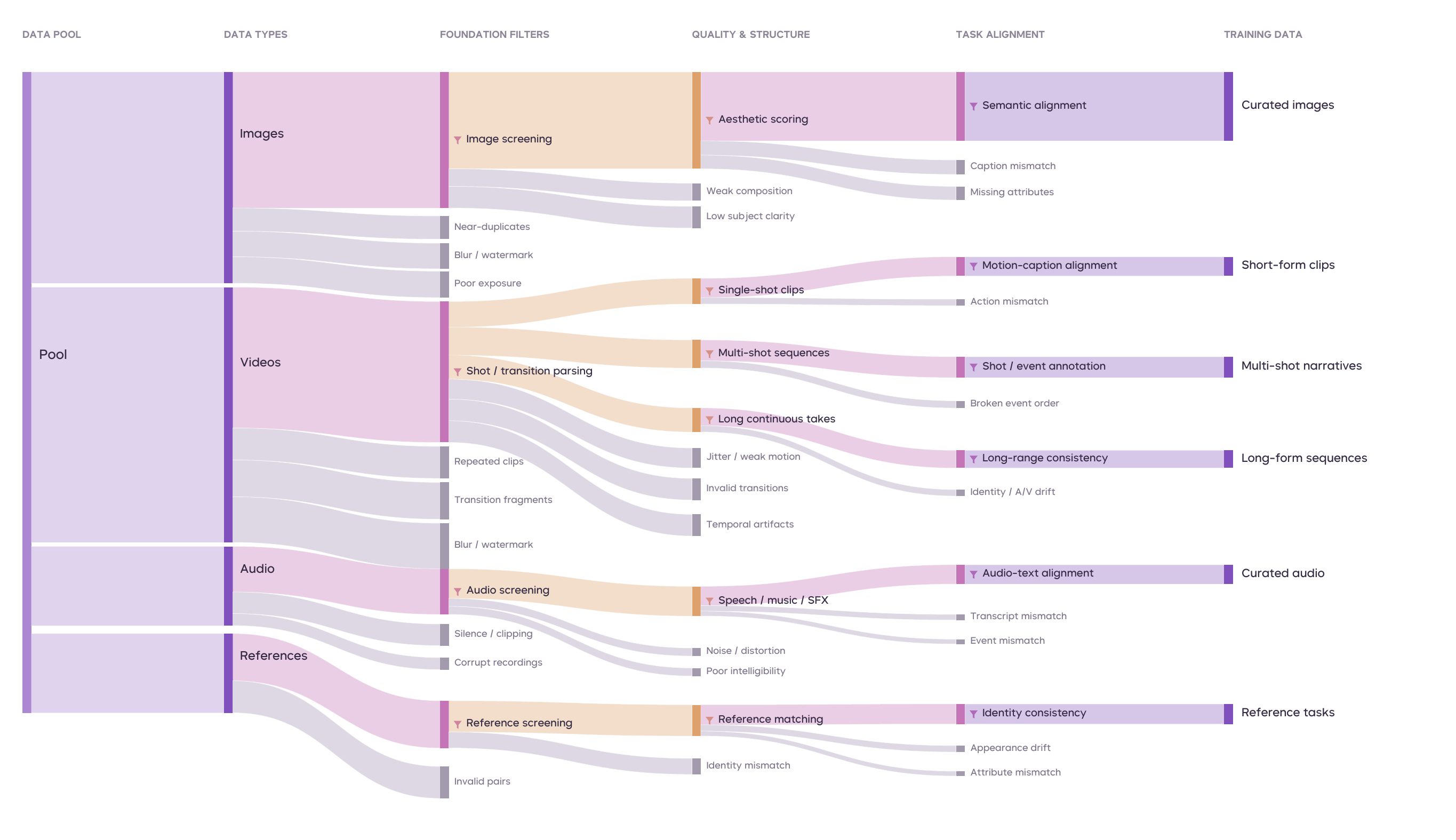}
\caption{\textbf{An operator view of data curation.} Illustrative quality, temporal-structure, and alignment operators refine image, video, audio, and reference-conditioned data. The video branch separates single-shot, multi-shot, and long-continuous targets; valid transitions are retained where appropriate. Gray branches indicate exclusion criteria. Operator groupings and ribbon widths are schematic, rather than a measured execution trace or data-volume report.}
\label{fig:training-data-recipe}
\end{figure}

Figure~\ref{fig:training-data-recipe} presents a conceptual operator view of data curation, connecting visual quality, motion, audio quality, semantic alignment, and reference consistency to the construction of training subsets.

\paragraph{Temporal structure and long-form sample construction.}
The video branch in Figure~\ref{fig:training-data-recipe} distinguishes single-shot clips, multi-shot narratives, and long continuous takes. Their curation requirements differ: transition frames can contaminate an otherwise continuous single-shot target, whereas valid shot boundaries are part of the supervision needed for multi-shot generation. The conceptual pipeline therefore includes hard-cut and gradual-transition parsing, removal of incomplete transition fragments, and grouping of coherent shots into longer event sequences. Long-form candidate selection emphasizes sustained action, recurring subjects, and relationships that remain meaningful over an extended interval. Shot order, event timing, motion descriptions, and audio--visual correspondence provide complementary annotation targets; consistency assessment concerns both individual shots and their relationships across the sequence. This view avoids reducing all video preparation to short-clip filtering and connects temporal data construction to the continued-training objectives below.

\paragraph{Pre-training: establishing multimodal priors.}
PT establishes the broad generative foundation on which subsequent control and refinement depend. A diverse corpus exposes the model to objects, scenes, actions, visual styles, and their associated language and sound. The objective of this stage is coverage: learning reusable visual, semantic, and temporal regularities rather than specializing prematurely to a narrow set of polished examples. These priors provide the vocabulary of content and dynamics that later stages must compose under explicit conditions. The training formulation uses flow matching in latent space: clean visual and audio latents are interpolated with noise, and the model learns the corresponding velocity fields. Image, video, and audio losses are normalized over their target tokens and combined with modality-specific weights, allowing the shared backbone to learn from heterogeneous training examples.

\paragraph{Continued training: from recognition to composition.}
CT develops the ability to use these priors under richer creative constraints. Reference-conditioned examples, complex interactions, and extended temporal structure shift the training emphasis from representing individual concepts to maintaining their relationships throughout a generated sequence. A supplied identity must remain recognizable as actions and viewpoints change; multiple conditions must be reconciled within the same scene; and an instruction must remain meaningful across event and shot transitions. This stage therefore connects broad generative competence to the compositional and temporal demands shared by generation and editing. Reference-conditioned training distinguishes conditioning tokens from prediction targets: supplied reference regions remain available to the model but are excluded from the target reconstruction loss. Stochastic condition dropping exposes the model to different amounts of guidance, while resolution and sequence-length limits control the computational budget of heterogeneous examples.

\paragraph{Supervised fine-tuning: refining fidelity without losing control.}
SFT concentrates supervision on curated demonstrations of the desired output quality. Selection emphasizes detail, composition, lighting, material appearance, natural motion, and coherent audiovisual presentation. The goal is to improve these properties jointly with instruction adherence and reference fidelity: an attractive frame is insufficient if the subject changes identity or the requested action is lost. High-quality demonstrations refine how learned content is rendered and sustained over time, building on the coverage and controllability developed earlier. Data curation combines aesthetic, image-quality, and temporal-quality screening with dedicated high-quality audio subsets. Per-source sampling weights control the contribution of curated reference and audiovisual examples, while the shared latent-space objective retains both visual and audio supervision.

\paragraph{Reinforcement learning: aligning choices with the complete brief.}
RL introduces evaluative feedback on the model's outputs, complementing the demonstration-based supervision of SFT. The relevant preferences concern not only appearance but also instruction following, reference consistency, temporal coherence, and physical plausibility. This stage aims to favor outputs that satisfy the creation as a whole when several visually plausible alternatives are available. The evaluation dimensions distinguish perceptual appeal from task completion: subject appearance is considered alongside requested actions, reference preservation, and continuity across events. This distinction is important because an attractive output can still fail the creation brief, and frame-level quality alone does not establish sequence-level correctness. Together, the four stages connect broad multimodal knowledge, structured control, and perceptual quality to the final behavior of a single unified generator.

\input{sec/efficient_inference}

\subsection{Creative Workflow Interface}
\label{report:sec:eval-interface}

Table~\ref{report:tab:capabilities} summarizes the supported creation interface. Text supplies narrative intent, while images, video, and audio provide concrete reference information. The ability to combine these conditions is especially useful when an identity, a product, a performance, or a visual treatment must survive a change in scene. The reference budget supports up to 30 images, 5 video clips, and 5 audio clips, allowing a creator to express a richer brief than a single prompt or start frame.

\input{tabs/report_capabilities}

The interface supports three task families: video generation and editing, image generation, and audio generation. Video creation accepts text, first-frame, first/last-frame, and multi-reference guidance, with or without generated audio. References can specify subject identity, products, motion, sound, and visual style, while editing instructions determine which content to change and which to preserve.

Duration and resolution extend this interface in complementary ways. Native generation up to 90 seconds permits an event to unfold through several stages and up to 40 shots, with sub-second temporal direction. Output resolutions range from 480P to 2K, including direct 2K video generation. These interface specifications describe the system's supported operating range. The individual examples in this report retain their own generation settings; a 30-second or lower-resolution illustration should not be read as a demonstration of the maximum setting.

%% file: sec/efficient_inference.tex
\Needspace{12\baselineskip}
\subsection{Efficient Inference and Deployment}
\label{report:sec:efficient-inference}

\begin{figure}[!t]
\centering
\includegraphics[width=\linewidth]{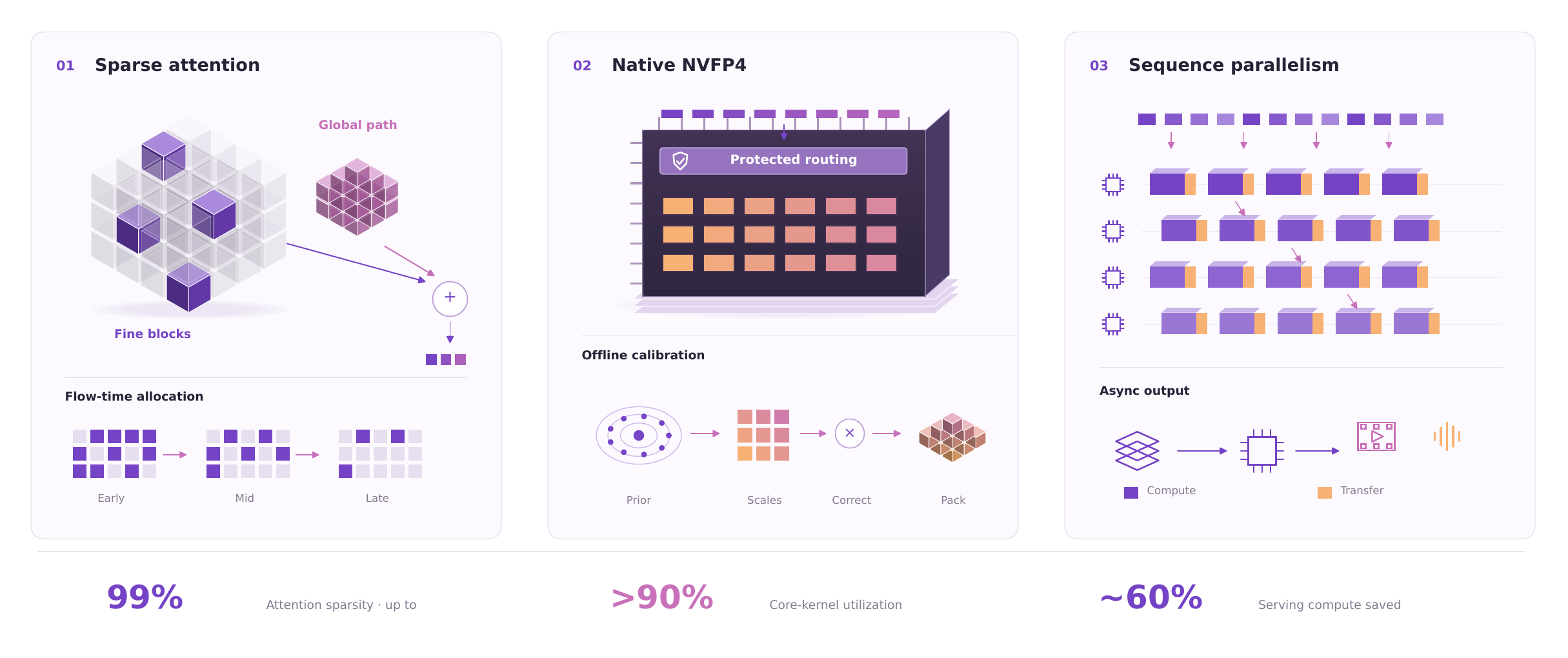}
\caption{\textbf{Efficient inference by co-design.} Sparse spatiotemporal interactions, precision-aware expert execution, and overlapped distributed execution address complementary costs. Reported measurements have distinct scopes: up to 99\% video attention sparsity, over 90\% effective roofline utilization for core kernels, and approximately 60\% aggregate serving compute cost reduction. Geometry and timing are schematic.}
\label{fig:efficient-inference}
\end{figure}

Long-form, high-resolution audiovisual generation turns inference into a joint compute, memory, and communication problem. A request with rich multimodal references can produce a spatiotemporal context exceeding one million tokens. At this scale, attention connectivity, expert execution, and distributed data movement must be designed together. Our inference stack addresses these costs through three coordinated mechanisms: allocating attention to informative interactions, assigning precision according to numerical sensitivity, and overlapping computation with communication (Figure~\ref{fig:efficient-inference}).

\paragraph{Executing structured sparse attention.}
The dual-branch attention design and flow-time allocation in Section~\ref{report:sec:architecture} define the retained interactions; the sparse runtime turns this structure into efficient matrix computation. Contiguous 3D blocks align selected local and cross-frame interactions with dense Tensor Core tiles, avoiding the partially masked work produced by an unstructured layout. Compact bitmaps encode block selection, while implicit sparse indexing and tiled on-chip data reuse reduce the overhead of traversing the sparse pattern. The hardware-native core kernels sustain over 90\% effective Tensor Core roofline utilization in the reported measurements.

\begin{figure}[!t]
\centering
\includegraphics[width=\linewidth]{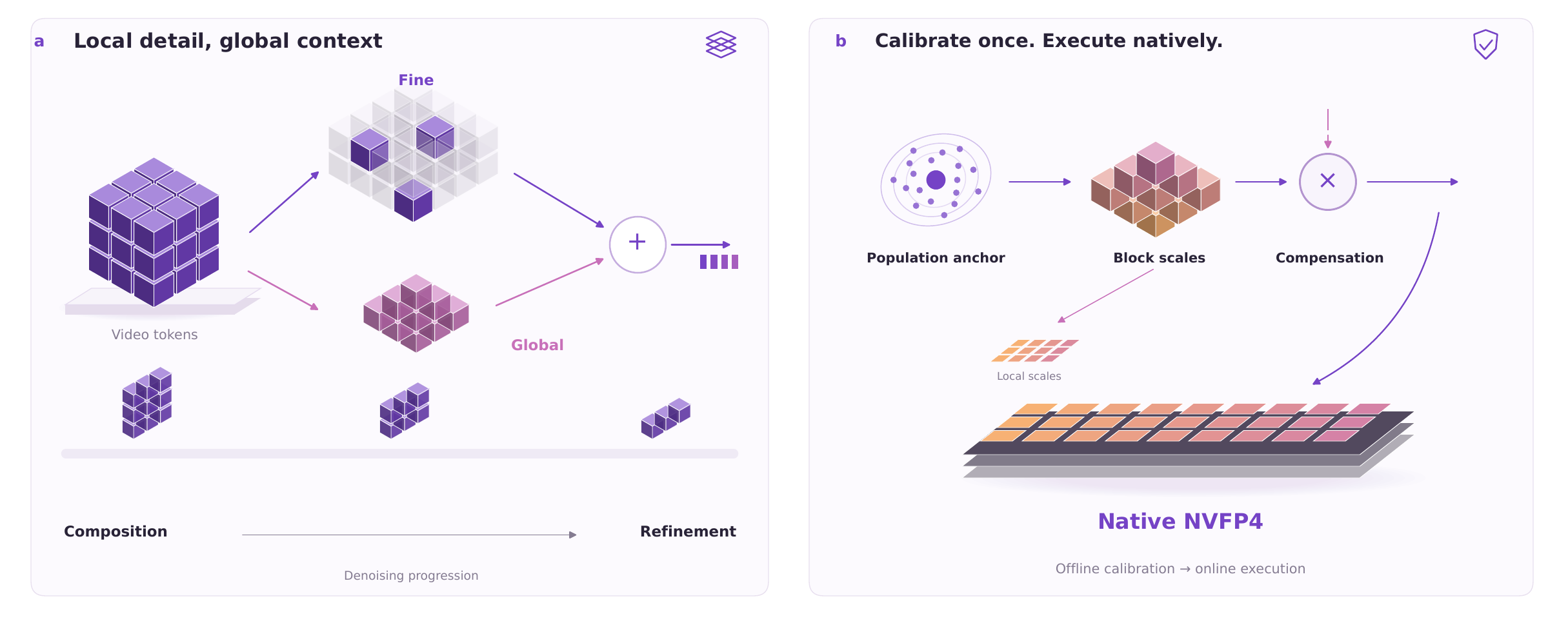}
\caption{\textbf{Adaptive sparsity and calibrated precision.} Left: fine and compressed global attention pathways preserve complementary information; the illustrative sequence below allocates more attention to early composition and less to later refinement. Right: population-anchored statistics, microblock scale selection, and gated error compensation prepare expert weights for native NVFP4 execution. All geometric layouts are qualitative schematics.}
\label{fig:efficiency-mechanisms}
\end{figure}

The runtime applies the flow-time budget without relying on a separate high-dimensional lookup table for every attention head. Sequence-size adaptation protects shorter inputs, where a small absolute number of retained blocks can damage fast motion or speech quality. Figure~\ref{fig:efficiency-mechanisms} connects the architectural allocation to its execution: greater context is retained during early composition, and the later refinement stages use a smaller attention budget. The plotted schedule is a qualitative illustration rather than a measured timing curve.

\paragraph{Precision guided by statistical sensitivity.}
Low precision is assigned selectively. Routing decisions, gates, and sensitive boundary operations retain higher precision, while routed expert feed-forward computation uses native NVFP4 Tensor Core execution with online activation quantization and fused grouped matrix multiplication. Calibration is performed offline (Figure~\ref{fig:efficiency-mechanisms}, right): population-anchored statistical estimates stabilize sparsely observed experts, microblock scale selection adapts to local weight distributions, and sequential compensation accounts for error through the gated nonlinear computation. The resulting weights retain the native execution layout and introduce no additional online calibration stage. Quantized activation packing also reduces the payload transferred during distributed execution.

\paragraph{Execution that hides data movement.}
Distributed sequence parallelism overlaps communication with useful computation through a multi-wave pipeline. Shape-parameterized kernels avoid repeated compilation along supported execution paths, while asynchronous staging and sequence-adaptive weight residency reduce exposed transfer stalls. These execution choices complement sparse attention and low-precision experts: reducing arithmetic alone would otherwise leave communication and memory movement as dominant costs. The integrated stack reports an approximately 60\% reduction in serving compute cost while maintaining audiovisual quality relative to the full-precision baseline. This aggregate cost result is distinct from attention sparsity and kernel utilization; it should not be interpreted as a 60\% reduction in end-to-end latency.

%% file: tabs/report_capabilities.tex
\begin{table}[H]
\centering
\caption{\textbf{Supported tasks and capabilities of PixVerse-Omni.} Reference limits and output specifications describe the supported system interface; individual examples use their own task settings.}
\label{report:tab:capabilities}
\fontsize{8.5}{10}\selectfont\setlength{\tabcolsep}{5pt}\renewcommand{\arraystretch}{1.10}
\begin{tabularx}{\linewidth}{@{}p{.12\linewidth}p{.24\linewidth}X@{}}
\toprule
Category & Feature & Supported scope \\
\midrule
\textcolor{aisink}{\textbf{Inputs}} & Modalities & Text, images, video, and audio; individual or combined references. \\
& Reference capacity & Up to 30 images, 5 video clips, and 5 audio clips. \\
& Reference video duration & Up to 60 seconds. \\
\midrule
\textcolor{aisink}{\textbf{Tasks}} & Video generation and editing & Text, first-frame, first/last-frame, or multi-reference guidance; with or without audio. \\
& Image generation & Text-to-image and reference-guided image generation. \\
& Audio generation & Text-to-audio generation. \\
\midrule
\textcolor{aisink}{\textbf{Control}} & Reference composition & Image collections, multiple characters, character--product combinations, and motion, camera, and sound references. \\
& Temporal direction & Up to 40 shots, with sub-second instructions for events and transitions. \\
& Visual direction & Style, camera motion, viewpoint, shot scale, and scene composition. \\
& Language and text & Multilingual speech generation and text rendering. \\
\midrule
\textcolor{aisink}{\textbf{Outputs}} & Modalities & Video with or without audio, standalone images, and standalone audio. \\
& Video duration & Native generation up to 90 seconds; online availability pending (see note below). \\
& Video resolution & 480P--2K, including direct 2K output. \\
\midrule
\textcolor{aisink}{\textbf{Use cases}} & Creative workflows & Cinematic storytelling, stylized creation, product and e-commerce videos, and user-generated content. \\
\bottomrule
\end{tabularx}
\par\vspace{3pt}
\begin{minipage}{\linewidth}
\footnotesize\textit{Online availability.} Due to current inference resource constraints, 90-second generation is not yet available on the online platform and will be enabled in a future release.
\end{minipage}
\end{table}

%% file: sec/report_evaluation.tex
\FloatBarrier
\begin{figure}[!t]
\centering
\includegraphics[width=\linewidth]{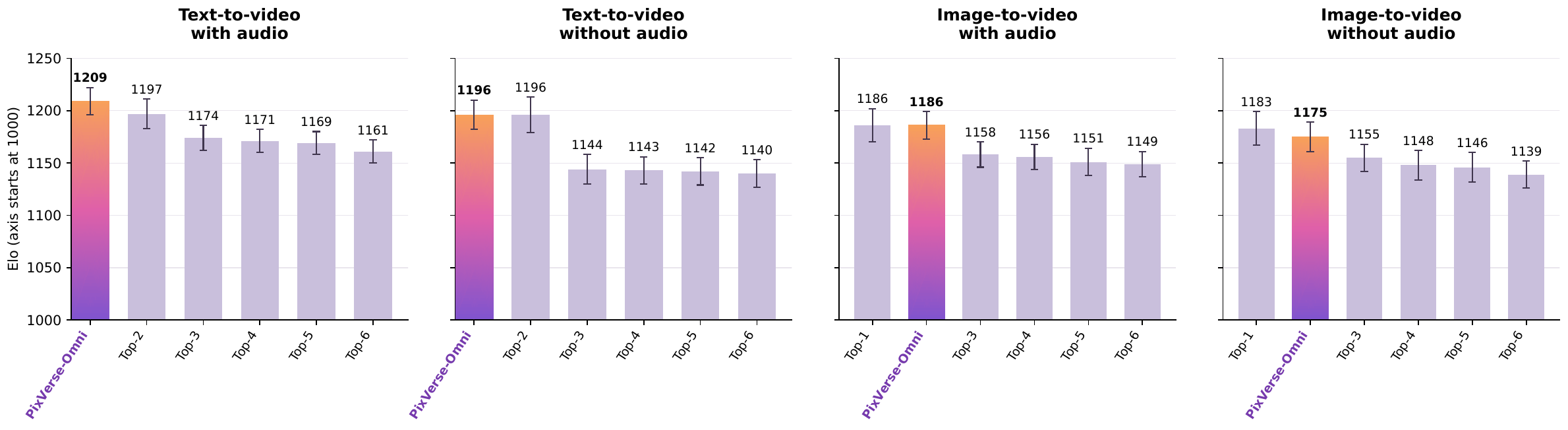}
\caption{\textbf{Artificial Analysis four-track comparison.} Top six entries in each public leaderboard on December 15, 2026, with competing systems labeled by their displayed positions within each track. PixVerse-Omni is listed as PixVerse V7 on the public leaderboards; the figure uses the paper's model name. Error bars show the reported 95\% intervals. Elo axes begin at 1000; scores should be compared within each track. PixVerse-Omni has a displayed rank interval of 1--2 in all four tracks. Rounded-score ties and overlapping intervals do not imply a statistically significant lead.}
\label{report:fig:aa-overall}
\end{figure}

\section{Evaluation and Analysis}
\label{report:sec:evaluation}

We examine three complementary dimensions of PixVerse-Omni: human preference across four Artificial Analysis video tracks, physical plausibility and causal behavior in an internal comparison, and robot-oriented generation on RBench.

\subsection{Artificial Analysis Video Evaluation}
\label{report:sec:leaderboards-draft}
\label{report:sec:aa}

We report the December 15, 2026 snapshot of the public AA-Video v2.1 leaderboards for text-to-video and image-to-video, each with and without audio~\citep{aa2026publict2v,aa2026publici2v}. PixVerse-Omni is listed publicly as PixVerse V7. It is displayed first in both text-to-video tracks and second in both image-to-video tracks, with Elo scores of 1209, 1196, 1186, and 1175, respectively (with audio followed by without audio for each task). The corresponding sample counts are 5,755, 5,978, 6,137, and 6,036. The displayed rank interval is 1--2 in all four tracks. Rounded Elo scores are tied with the other top-two entry in text-to-video without audio (1196) and image-to-video with audio (1186); these results do not establish a statistically significant lead.

The category profiles below come from a separate, archived evaluation report dated December 7, 2026~\citep{aa2026pixverse}. They describe that report's evaluated model and comparator set; they are not a category-level breakdown of the December 15 public leaderboard. The two snapshots are reported separately and are not used to infer changes in performance over time. The results span both perceptual quality and execution of a creative brief. PixVerse-Omni ranks first on 8 of 10 capabilities for text-to-video with audio, 6 of 8 for text-to-video without audio, 7 of 10 for image-to-video with audio, and 7 of 8 for image-to-video without audio. Leading categories include multi-scene narrative, complex composition, and several aspects of physical and temporal coherence. The use-case evaluation likewise records first-place results in 8, 6, 7, and 7 of the ten categories, respectively. These categories include cinematic creation, marketing, retail, and consumer video, connecting the aggregate preference results to practical production settings.

Category performance remains task dependent. In the audio tracks, dialogue and lip synchronization trail the leading category model; image-conditioned human anatomy and camera control also leave room for improvement. Image-to-video without audio is strongest in seven of eight capability categories, while spatio-temporal consistency remains below the category leader. These differences motivate targeted improvements even when overall preference is high.

\begin{figure}[!ht]
\centering
\includegraphics[width=\linewidth]{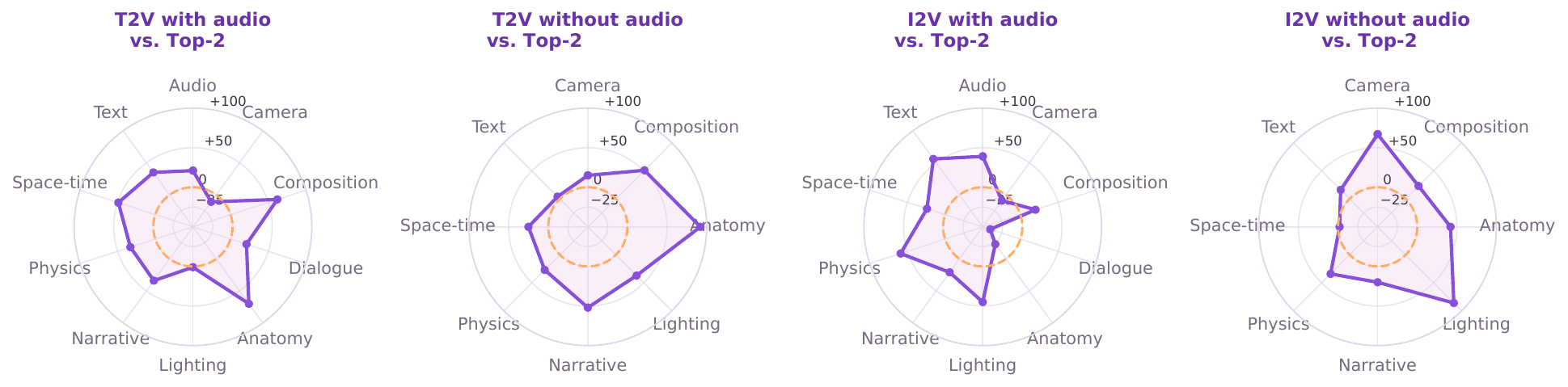}
\caption{\textbf{Archived capability profiles (December 7, 2026).} Each panel reports the category Elo difference from the reference model labeled Top-2. The dashed circle is the runner-up baseline; positive values favor PixVerse-Omni. Top-2 denotes the comparator selected in that archived report, not necessarily the system occupying that position on December 15. These profiles are separate from the current overall rankings.}
\label{report:fig:aa-capabilities}
\end{figure}

\FloatBarrier
\subsection{V-Pitfalls: Physical Plausibility and Causal Events}
\label{report:sec:eval-physics}

Drawing on the physical and causal evaluation perspective of PhysLoop~\citep{chen2026physloop}, we construct \textbf{V-Pitfalls}, a benchmark of \textbf{300 challenging cases} for evaluating physical plausibility and causal event progression in generated videos. It covers 15 categories with 20 cases per category (Table~\ref{report:tab:physics-taxonomy}). The benchmark probes whether the requested interactions and changes of state unfold coherently over time, extending evaluation beyond visual appearance alone. Each case is assessed along six dimensions: physical plausibility, causal ordering, visual realism, temporal consistency, instruction following, and freedom from critical defects. The four-model comparison includes PixVerse-Omni and three baselines on the same \textbf{297 prompts} with complete six-dimensional scores from all three judges: Gemini 4 Neon High, gpt-6.2-sol, and Qwen3-VL-32B-Instruct.

\input{tabs/report_physics_taxonomy}

\input{tabs/report_physics}

Averaging the three reported judge means gives PixVerse-Omni the highest score in all six dimensions. Baseline labels Top-2, Top-3, and Top-4 follow their mean score across the six dimensions in this aggregate and remain fixed in the per-judge plots. Its physical plausibility and causal ordering scores are \textbf{4.18} and \textbf{4.54}; instruction following and freedom from critical defects reach \textbf{4.31} and \textbf{4.11}. Top-3 scores 3.87, 4.04, 3.66, and 3.54 on these dimensions, respectively. Visual realism and temporal consistency are closer among the stronger systems, emphasizing the importance of evaluating requested actions and failure modes alongside appearance.

\begin{figure}[!ht]
\centering
\includegraphics[width=.94\linewidth]{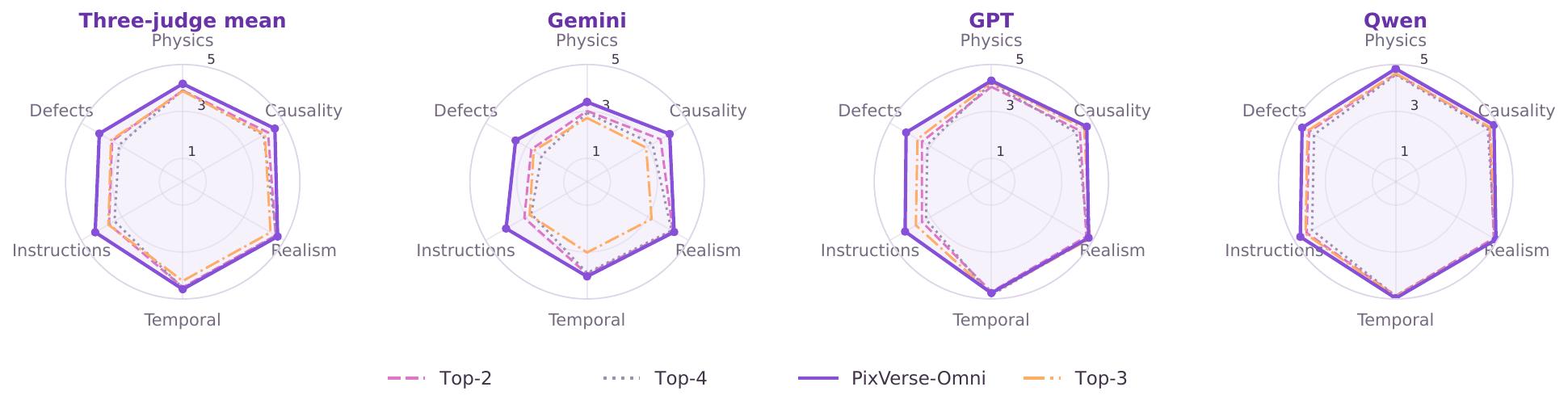}
\caption{\textbf{Aggregate and per-judge physical capability profiles.} Three-judge means and individual Gemini, GPT, and Qwen scores on 297 shared prompts, all using 0--5 radial axes. Judge-specific rankings differ.}
\label{report:fig:physics-judges}
\end{figure}

\noindent\begin{minipage}{\linewidth}
Individual-judge results reveal meaningful variation. GPT assigns Top-3 the highest visual-realism score and Top-4 the highest temporal-consistency score, while the three-judge aggregate favors PixVerse-Omni in both dimensions.
\end{minipage}\par

\begin{figure}[htbp]
\centering
\includegraphics[width=\linewidth]{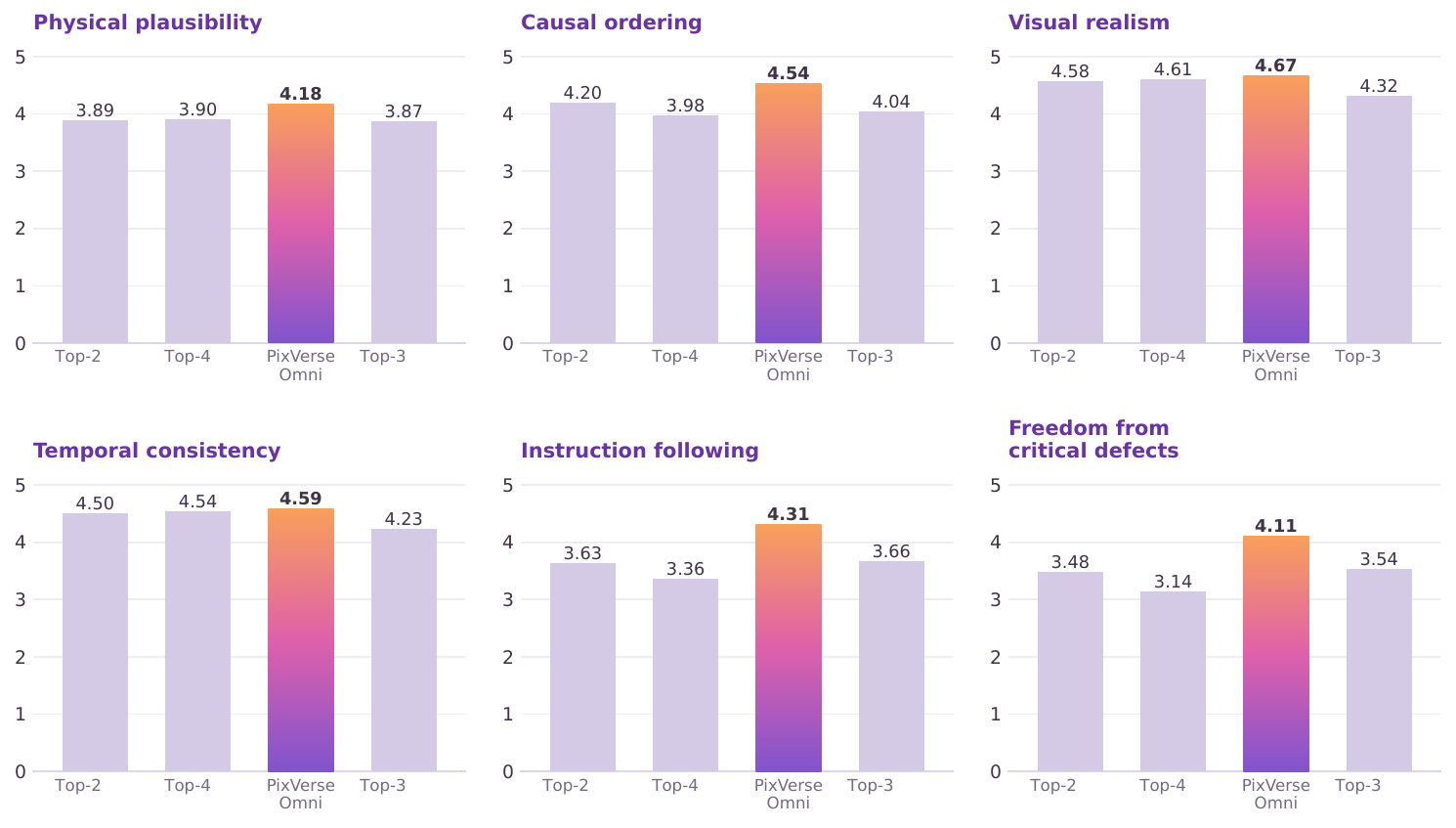}
\caption{\textbf{Physical and causal evaluation across four models.} Equal-weight averages of the three reported judge means on the same 297 prompts, using a full 0--5 plotting axis. The comparison retains each system's evaluated prompt configuration; no statistical significance is inferred.}
\label{report:fig:physics-metrics}
\end{figure}

\FloatBarrier
\subsection{RBench: Robot-Oriented Video Generation}
\label{report:sec:rbench}

RBench evaluates image-to-video generation for embodied interactions across five task categories and four robot embodiments~\citep{deng2026rbench}. We use its Qwen evaluator track and retain the published overall score and category scores. Baseline labels follow the overall ranking in the combined comparison set and are reused across category plots; Top-2a and Top-2b distinguish tied entries. Table~\ref{report:tab:rbench-all} combines the December 9, 2026 public leaderboard snapshot with the PixVerse-Omni, Top-5, and Top-2a results supplied for this report. These added results are not represented as independently verified public leaderboard entries.

PixVerse-Omni has the highest reported overall score in this comparison set, \textbf{0.811}. It leads the comparison in spatial relationships (0.948), multi-entity collaboration (0.978), and long-horizon planning (0.881). Top-2a scores 0.788 overall and 0.858 in visual reasoning, compared with 0.855 for PixVerse-Omni. The Top-2a mean is computed from 644 available results out of 650 requested samples; the remaining six samples are not assigned zero scores. We retain the source-reported means and do not recompute the rows on a common sample intersection. This comparison therefore describes the reported results, rather than a strictly matched-sample evaluation. The examples span structured interactions across multiple entities and extended action sequences. Performance varies across robot embodiments; the highest overall score does not imply leadership on every embodiment-specific metric.

\input{tabs/report_rbench_all}
\begin{figure}[!htbp]
\centering
\includegraphics[width=\linewidth]{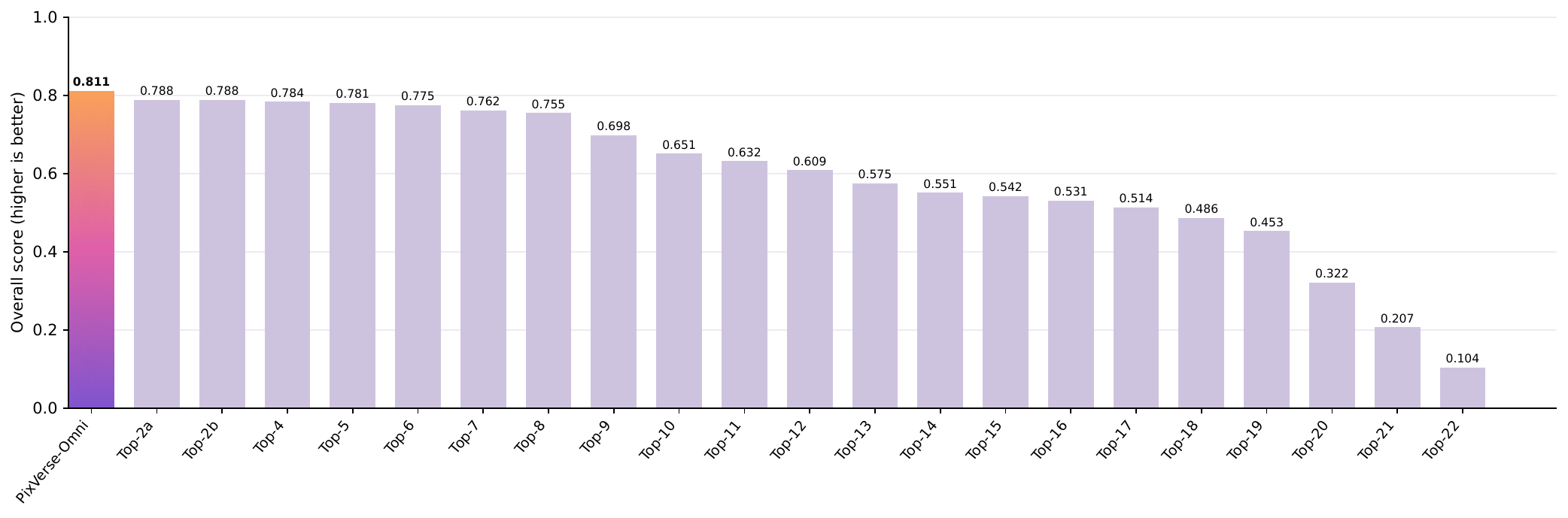}
\caption{\textbf{Overall RBench scores.} The full 22-model comparison uses the Qwen evaluator. The purple-to-orange gradient highlights PixVerse-Omni; all other models use pale lavender. PixVerse-Omni, Top-5, and Top-2a are author supplied.}
\label{report:fig:rbench-overall}
\par\vspace{6pt}
\includegraphics[width=.90\linewidth,height=.48\textheight,keepaspectratio]{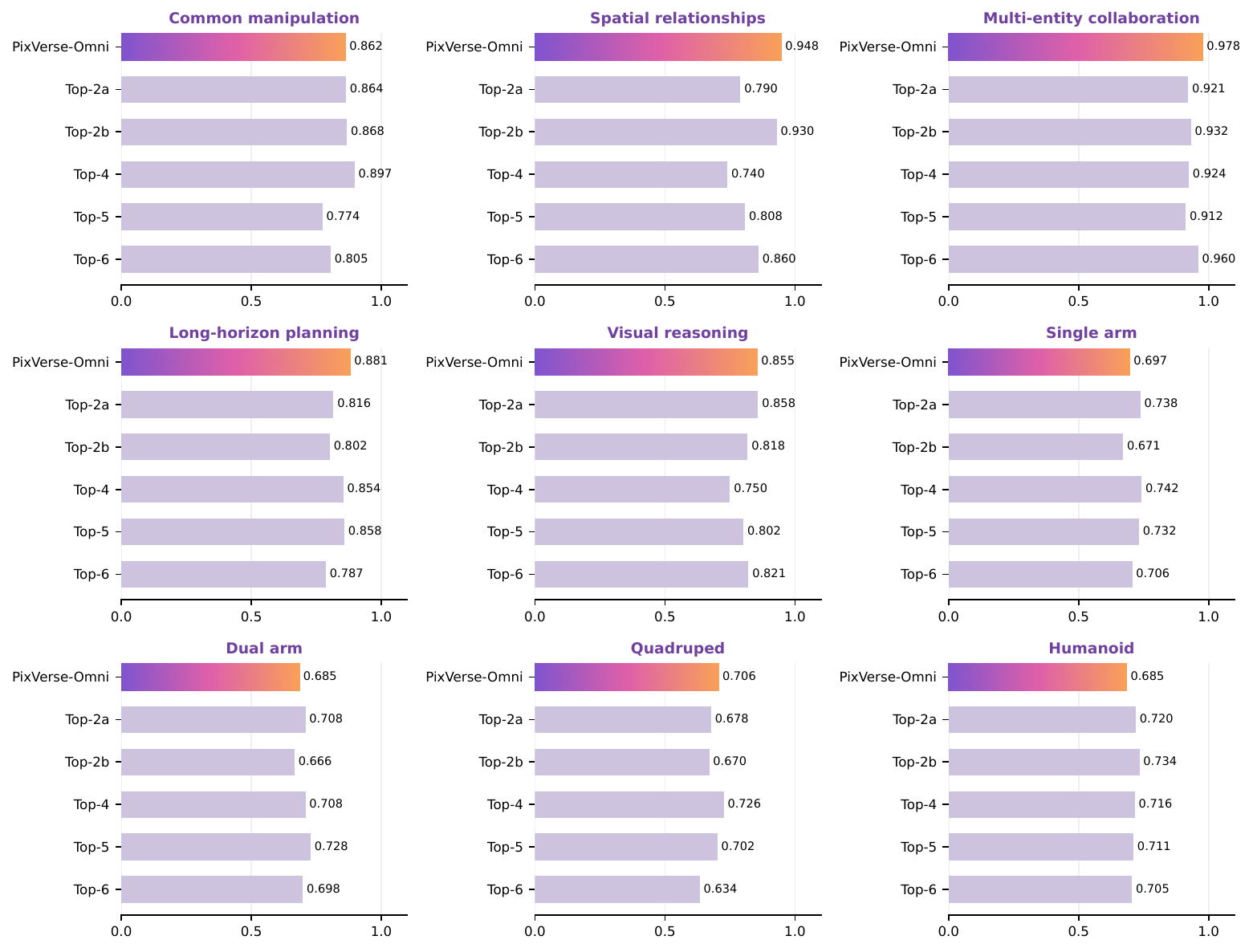}
\caption{\textbf{RBench category scores.} Five task categories and four robot embodiments are compared using the same six models with the highest overall scores. All axes start at zero. The overall score is reported separately in Figure~\ref{report:fig:rbench-overall}.}
\label{report:fig:rbench-categories}
\end{figure}

%% file: tabs/report_physics_taxonomy.tex
\begin{table}[!htbp]
\centering
\caption{\textbf{V-Pitfalls category coverage.} The benchmark contains 15 categories with 20 cases each, totaling 300 cases.}
\label{report:tab:physics-taxonomy}
\small\setlength{\tabcolsep}{5pt}\renewcommand{\arraystretch}{1.12}
\begin{tabularx}{\linewidth}{@{}p{.37\linewidth}X@{}}
\toprule
Category & Evaluation focus \\
\midrule
Object count and spontaneous duplication & Preservation of object counts throughout interactions. \\
Component count during collapse & Continuity of parts as structures fall or disassemble. \\
Liquid level and container continuity & Consistent fluid volume, liquid levels, and container geometry. \\
Stillness before triggering & Objects remain at rest until the initiating event. \\
Motion after stopping & Objects remain stopped without spontaneous motion. \\
Trajectories and dissipation & Plausible paths, deceleration, damping, and energy loss. \\
Liquid impact and splashing & Coherent fluid responses to impact and contact. \\
Fracture and fragment realism & Plausible breakage, fragment formation, and subsequent motion. \\
Body turns and articulation & Anatomically coherent turning and joint movements. \\
Hand--object contact and handover & Stable grasping, contact, release, and object transfer. \\
Consistency across shot scales & Stable subjects and scenes between near and far views. \\
Close-ups at normal speed & Detailed interactions with natural motion timing. \\
Occlusion and identity preservation & Object and subject continuity through occlusion. \\
Mechanical constraints and coupling & Motion consistent with connected parts and mechanisms. \\
Deformation, recovery, and residual effects & Plausible shape changes, recovery, and lasting deformation. \\
\bottomrule
\end{tabularx}
\end{table}

%% file: tabs/report_physics.tex
\begin{table}[htbp]
\centering
\caption{\textbf{V-Pitfalls evaluation on 297 common prompts from the 300-case benchmark.} Scores are equal-weight means of the three reported judge means, on a 1--5 scale. Source means are rounded to two decimals. PixVerse-Omni uses PE v2.3; Top-3 uses the original prompt. Baseline labels follow their mean across all six dimensions in the three-judge aggregate. Bold indicates the highest mean, without a significance claim.}
\label{report:tab:physics}
\small\setlength{\tabcolsep}{4pt}\renewcommand{\arraystretch}{1.13}
\begin{tabularx}{\linewidth}{@{}l*{4}{>{\centering\arraybackslash}X}@{}}
\toprule
Dimension & Top-2 & Top-4 & Top-3 & PixVerse-Omni \\
\midrule
Physical plausibility & 3.89 & 3.90 & 3.87 & \textbf{4.18} \\
Causal ordering & 4.20 & 3.98 & 4.04 & \textbf{4.54} \\
Visual realism & 4.58 & 4.61 & 4.32 & \textbf{4.67} \\
Temporal consistency & 4.50 & 4.54 & 4.23 & \textbf{4.59} \\
Instruction following & 3.63 & 3.36 & 3.66 & \textbf{4.31} \\
Freedom from critical defects & 3.48 & 3.14 & 3.54 & \textbf{4.11} \\
\bottomrule
\end{tabularx}
\end{table}

%% file: tabs/report_rbench_all.tex
\begin{table}[htbp]
\centering
\caption{\textbf{RBench results with the Qwen evaluator.} Overall and all nine category scores for 22 models. Higher is better. Labels use the overall rank, with ties preserved; Top-2a and Top-2b distinguish the two tied entries. PixVerse-Omni, Top-5, and Top-2a are author-supplied results; the other scores come from the public Qwen leaderboard snapshot of December 9, 2026. Top-2a averages 644 available results out of 650 requested samples, without zero-imputing the remaining six. Rows retain their source-reported sample coverage and are not recomputed on a common intersection. Bold denotes column maxima.}
\label{report:tab:rbench-all}
\label{report:tab:rbench-tasks}
\label{report:tab:rbench-embodiments}
\fontsize{7}{8.5}\selectfont\setlength{\tabcolsep}{2.3pt}\renewcommand{\arraystretch}{1.25}
\begin{tabular*}{\linewidth}{@{\extracolsep{\fill}}rlrrrrrrrrrr@{}}
\toprule
 & & & \multicolumn{5}{c}{Task categories} & \multicolumn{4}{c}{Robot embodiments} \\
\cmidrule(lr){4-8}\cmidrule(l){9-12}
Rank & Model & Overall & Manip. & Spatial & Multi. & Long. & Reason. & Single & Dual & Quad. & Human. \\
\midrule
\rowcolor{aispurple!12}
1 & \textbf{PixVerse-Omni} & \textbf{0.811} & 0.862 & \textbf{0.948} & \textbf{0.978} & \textbf{0.881} & 0.855 & 0.697 & 0.685 & 0.706 & 0.685 \\
2 & Top-2a & 0.788 & 0.864 & 0.790 & 0.921 & 0.816 & \textbf{0.858} & 0.738 & 0.708 & 0.678 & 0.720 \\
2 & Top-2b & 0.788 & 0.868 & 0.930 & 0.932 & 0.802 & 0.818 & 0.671 & 0.666 & 0.670 & 0.734 \\
4 & Top-4 & 0.784 & \textbf{0.897} & 0.740 & 0.924 & 0.854 & 0.750 & \textbf{0.742} & 0.708 & \textbf{0.726} & 0.716 \\
5 & Top-5 & 0.781 & 0.774 & 0.808 & 0.912 & 0.858 & 0.802 & 0.732 & 0.728 & 0.702 & 0.711 \\
6 & Top-6 & 0.775 & 0.805 & 0.860 & 0.960 & 0.787 & 0.821 & 0.706 & 0.698 & 0.634 & 0.705 \\
7 & Top-7 & 0.762 & 0.843 & 0.840 & 0.892 & 0.705 & 0.820 & 0.696 & 0.706 & 0.632 & 0.720 \\
8 & Top-8 & 0.755 & 0.856 & 0.665 & 0.899 & 0.716 & 0.790 & 0.708 & \textbf{0.730} & 0.674 & \textbf{0.759} \\
9 & Top-9 & 0.698 & 0.709 & 0.660 & 0.921 & 0.681 & 0.550 & 0.688 & 0.678 & 0.670 & 0.728 \\
10 & Top-10 & 0.651 & 0.836 & 0.685 & 0.846 & 0.657 & 0.524 & 0.509 & 0.568 & 0.578 & 0.656 \\
11 & Top-11 & 0.632 & 0.688 & 0.512 & 0.768 & 0.597 & 0.507 & 0.646 & 0.647 & 0.639 & 0.688 \\
12 & Top-12 & 0.609 & 0.678 & 0.465 & 0.814 & 0.490 & 0.354 & 0.698 & 0.602 & 0.666 & 0.710 \\
13 & Top-13 & 0.575 & 0.507 & 0.500 & 0.848 & 0.353 & 0.405 & 0.660 & 0.632 & 0.611 & 0.656 \\
14 & Top-14 & 0.551 & 0.598 & 0.402 & 0.722 & 0.450 & 0.420 & 0.511 & 0.534 & 0.638 & 0.682 \\
15 & Top-15 & 0.542 & 0.688 & 0.400 & 0.702 & 0.465 & 0.270 & 0.519 & 0.562 & 0.604 & 0.664 \\
16 & Top-16 & 0.531 & 0.546 & 0.400 & 0.687 & 0.324 & 0.358 & 0.612 & 0.574 & 0.654 & 0.628 \\
17 & Top-17 & 0.514 & 0.465 & 0.505 & 0.591 & 0.302 & 0.386 & 0.589 & 0.570 & 0.584 & 0.633 \\
18 & Top-18 & 0.486 & 0.450 & 0.382 & 0.734 & 0.358 & 0.286 & 0.487 & 0.487 & 0.588 & 0.603 \\
19 & Top-19 & 0.453 & 0.455 & 0.240 & 0.630 & 0.197 & 0.345 & 0.403 & 0.500 & 0.670 & 0.635 \\
20 & Top-20 & 0.322 & 0.290 & 0.240 & 0.426 & 0.096 & 0.030 & 0.374 & 0.422 & 0.494 & 0.524 \\
21 & Top-21 & 0.207 & 0.118 & 0.140 & 0.082 & 0.019 & 0.030 & 0.344 & 0.390 & 0.380 & 0.364 \\
22 & Top-22 & 0.104 & 0.029 & 0.065 & 0.025 & 0.000 & 0.000 & 0.290 & 0.106 & 0.251 & 0.170 \\
\bottomrule
\end{tabular*}
\vspace{4pt}
\parbox{\linewidth}{\scriptsize Manip.: common manipulation; Spatial: spatial relationships; Multi.: multi-entity collaboration; Long.: long-horizon planning; Reason.: visual reasoning. Single/Dual: single/dual robot arms; Quad.: quadruped; Human.: humanoid.}
\end{table}

%% file: sec/report_showcase_v07.tex
\clearpage
\section{Capabilities and Applications}
\label{report:sec:showcase}
The qualitative results cover long-form generation, multimodal reference control, and visual quality. Within each area, task-based subsections group related examples and show the inputs and generated moments that support them. Captions specify the input conditions and duration of each example.

\subsection{Long-Form Generation and Temporal Control}
\input{sec/showcase_v07/longform}

\subsection{Omni-Modal References and Controllable Editing}
\input{sec/showcase_v07/references}

\subsection{Visual Quality and World Understanding}
\input{sec/showcase_v07/visual}

%% file: sec/showcase_v07/longform.tex
\label{report:sec:longform}

The four storyboards span 40 to 90 seconds. Each panel shows a frame from one observed shot, its duration, and its position on the timeline.

\subsubsection{Cinematic Narrative}

A pocket watch rolls across the floor of a midnight train. When the doors open, the passenger steps onto a steam-filled platform to meet a woman in a red scarf. Close-ups of the watch link their encounter to his return to the carriage at dawn.

\begin{figure}[H]

\centering

\includegraphics[width=\linewidth,height=.60\textheight,keepaspectratio]{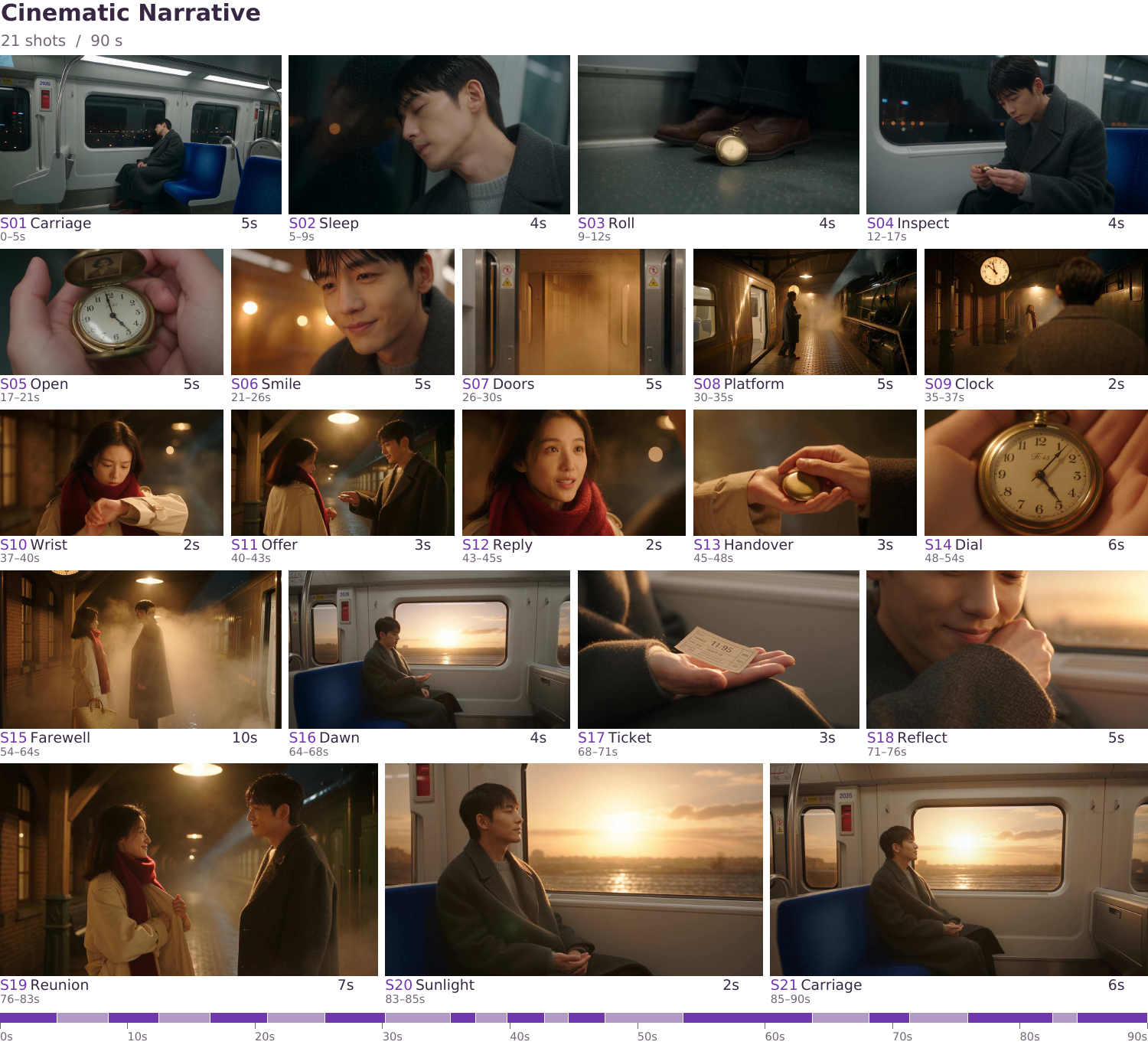}

\caption{\textbf{Cinematic Narrative.} 21 shots across 90 seconds. Frames are sampled directly from the generated video.}

\label{selected:fig:shots-investiture}

\end{figure}

\FloatBarrier

\clearpage
\subsubsection{Action Choreography}

A rain-soaked street gives way to a subway tunnel where two figures confront a swarm of masks. Wide views establish the confrontation, while closer exchanges follow the characters through the action. The sequence ends on a rooftop at dawn.

\begin{figure}[!t]

\centering

\includegraphics[width=\linewidth]{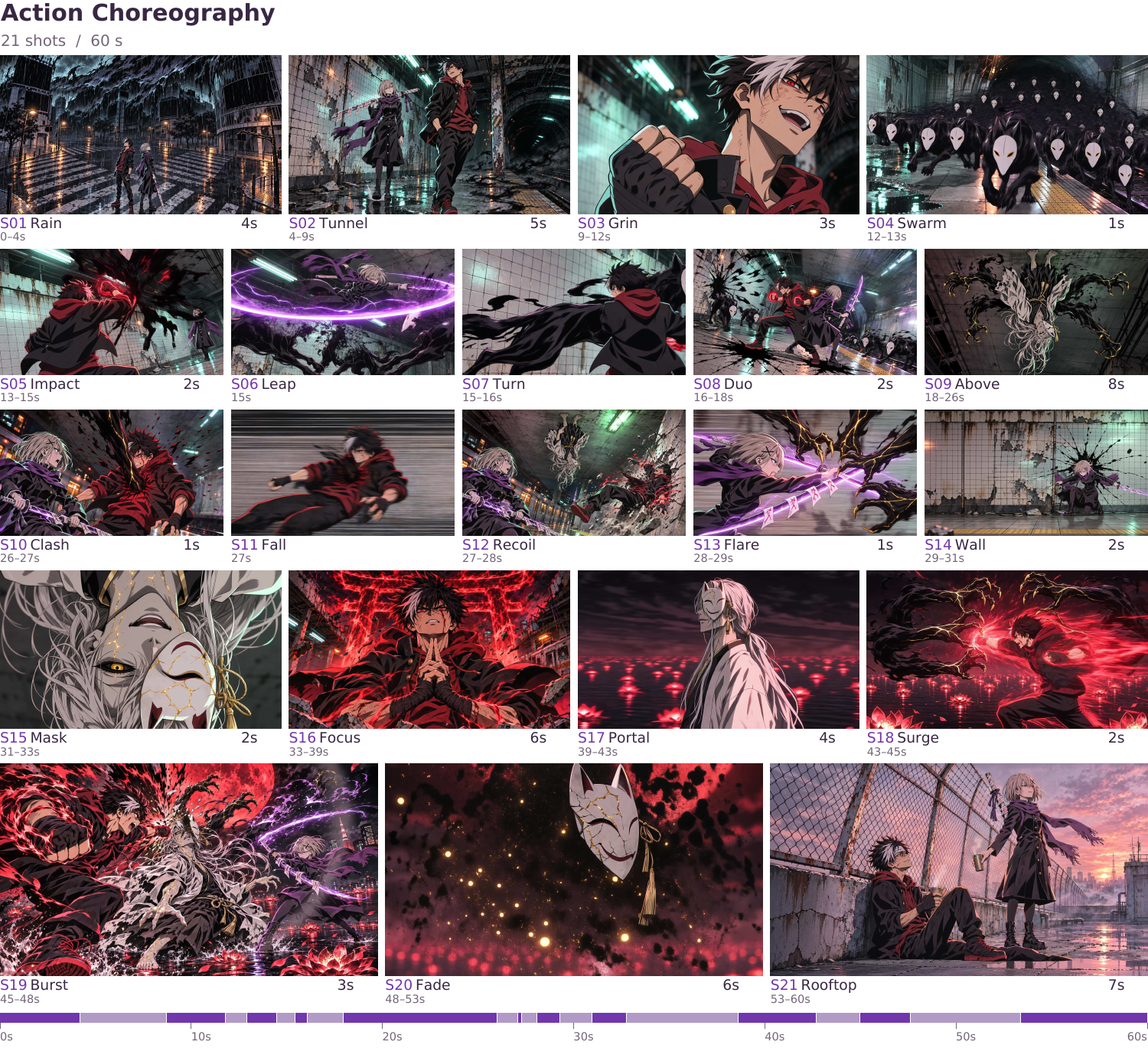}

\caption{\textbf{Action Choreography.} 21 shots across 60 seconds. Frames are sampled directly from the generated video.}

\label{selected:fig:shots-combat}

\end{figure}

\FloatBarrier

\clearpage
\subsubsection{Promotional Storytelling}

The 40-second promotional sequence follows an animal cast through a city park, linking a sports-car opening with skateboarding, roller skating, street dance and basketball. Wide group scenes alternate with character reactions and action details. Brief inserts accelerate the later montage before a continuous pullback reveals the park and surrounding skyline. The storyboard identifies the action and timing of each of the 23 shots.

\begin{figure}[!t]

\centering

\includegraphics[width=\linewidth]{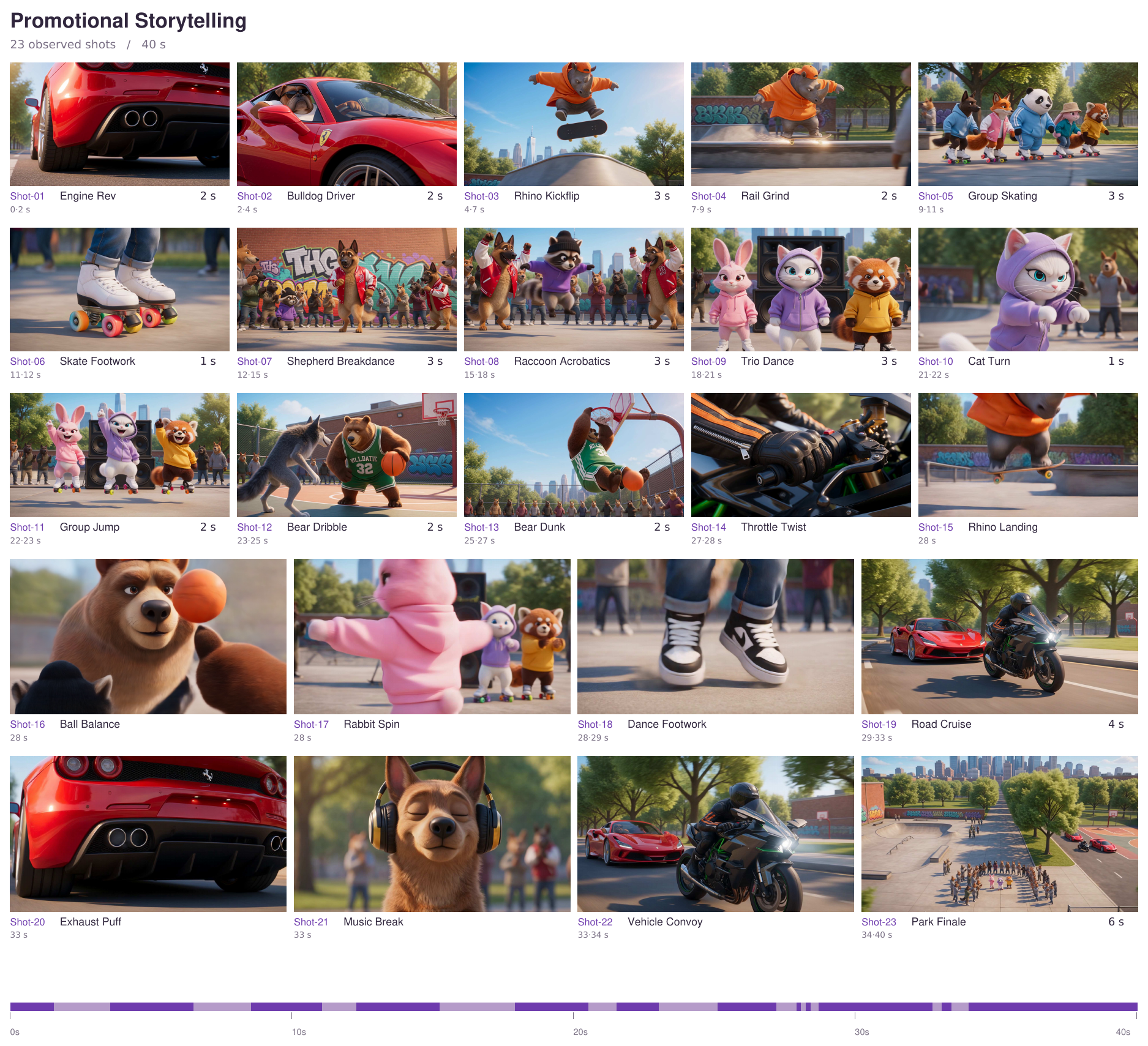}

\caption{\textbf{Promotional Storytelling.} 23 shots across 40 seconds, sampled from the generated video. Shot labels summarize the visible action.}

\label{selected:fig:shots-promotion}

\end{figure}

\FloatBarrier

\clearpage
\subsubsection{Product Advertising}

A cobalt-blue bottle appears first in silhouette, then beneath concrete arches and inside an ice cavern. Close-ups of droplets, ice cubes and a pour give way to a radial arrangement of bottles. The final shot holds on the AURA name as the camera pulls back.

\begin{figure}[!t]

\centering

\includegraphics[width=\linewidth]{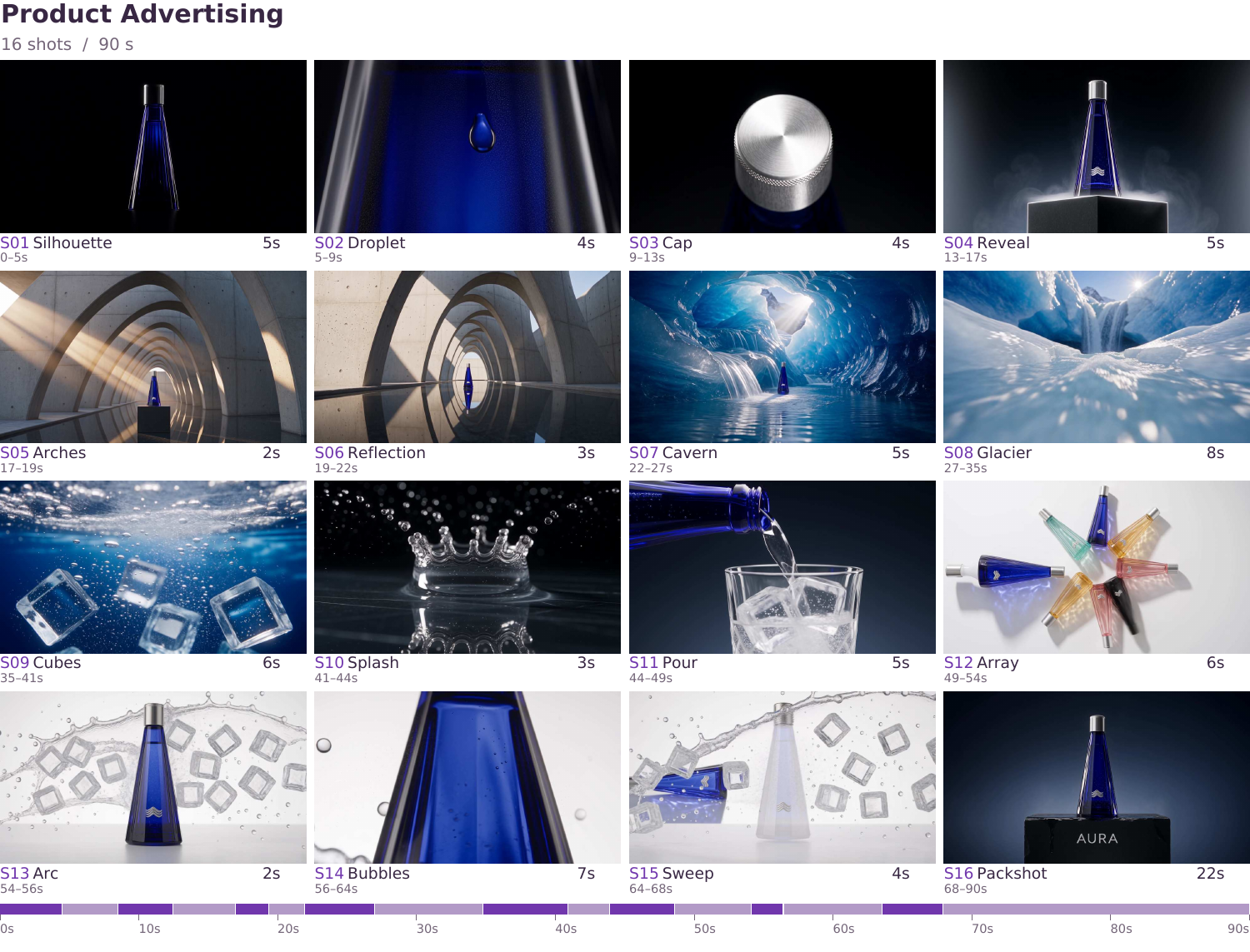}

\caption{\textbf{Product Advertising.} 16 shots across 90 seconds. Frames are sampled directly from the generated video.}

\label{selected:fig:shots-commercial}

\end{figure}

\FloatBarrier

%% file: sec/showcase_v07/references.tex
\label{report:sec:references}
The selected reference cases separate the roles of appearance, props, cast, setting and motion. Figures expose the supplied inputs alongside generated frames, so that a visually attractive result can also be checked against the creative brief.
\label{v3:sec:reference-taxonomy}

\FloatBarrier

\subsubsection{Identity, Wardrobe and Attribute Binding}
The outfit-transfer example supplies identity, clothing and room references separately. The brunette identity comes from the first image, while the brown sleeveless top and white trousers come from the clothing reference. Five sampled views show the subject in the requested outfit and setting.

\begin{figure}[!htbp]
\centering
\includegraphics[width=.96\linewidth,height=.37\textheight,keepaspectratio]{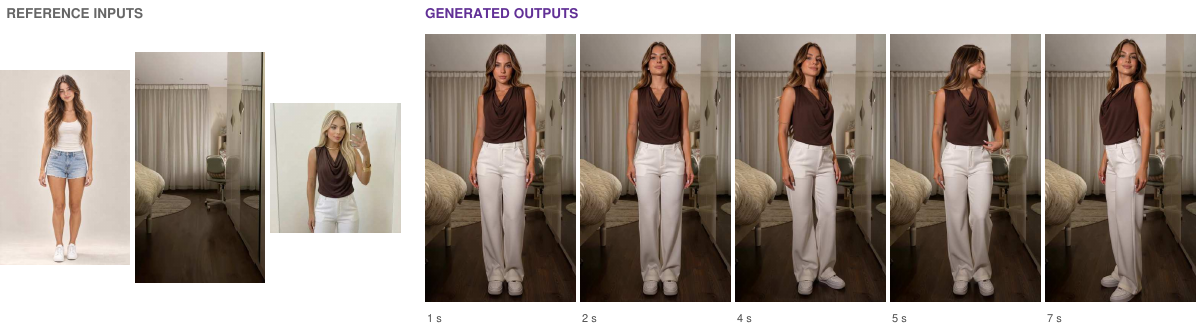}
\caption{\textbf{Identity and wardrobe binding.} Three images separately provide the subject's identity, the requested outfit and the room. Five sampled output moments are shown.}
\label{v2:fig:reference-fashion}
\end{figure}

\FloatBarrier

\subsubsection{Multi-Character and Image-Collection Composition}
Five character sheets and one collection of location views define a group of friends in an old internet caf\'e. The generated sequence introduces the shared room, moves into individual reactions and returns to a five-person composition. Clothing, glasses and seating provide visible cues for distinguishing the cast. The location collage counts as one image input, giving six images in total; dialogue and sound are requested in text.
\label{v3:sec:reference-collections}

\begin{figure}[!htbp]
\centering
\includegraphics[width=.96\linewidth,height=.37\textheight,keepaspectratio]{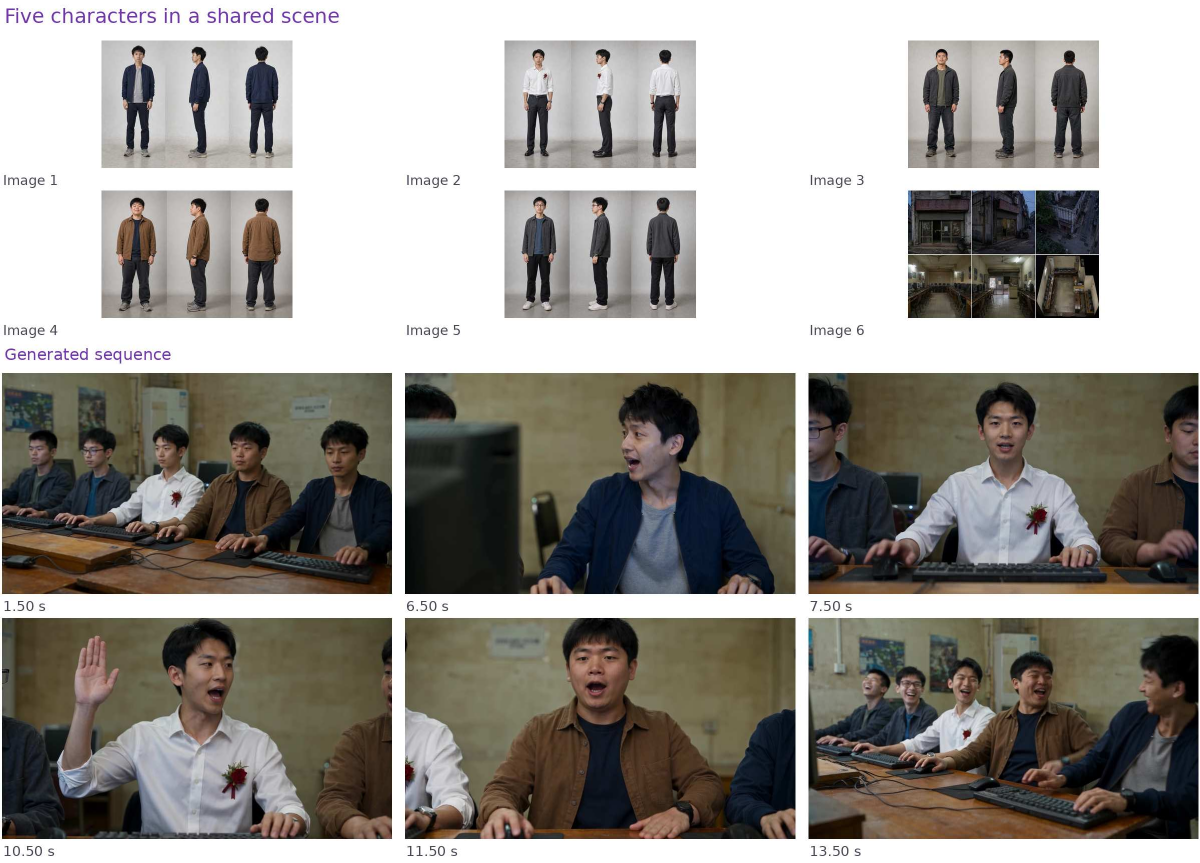}
\caption{\textbf{Five characters from six image inputs.} The complete input set precedes six moments from the 21-second generated story.}
\label{selected:fig:cast}
\end{figure}

\FloatBarrier

\subsubsection{Product, Style and Environment References}
Two product photographs define the perfume bottle's tapered glass body, wood-grain cap and label placement. A third image supplies golden sparks. The output combines these roles in a moving product presentation: the bottle remains the visual anchor as the framing and surrounding light effects change.

\begin{figure}[!htbp]
\centering
\includegraphics[width=.96\linewidth,height=.37\textheight,keepaspectratio]{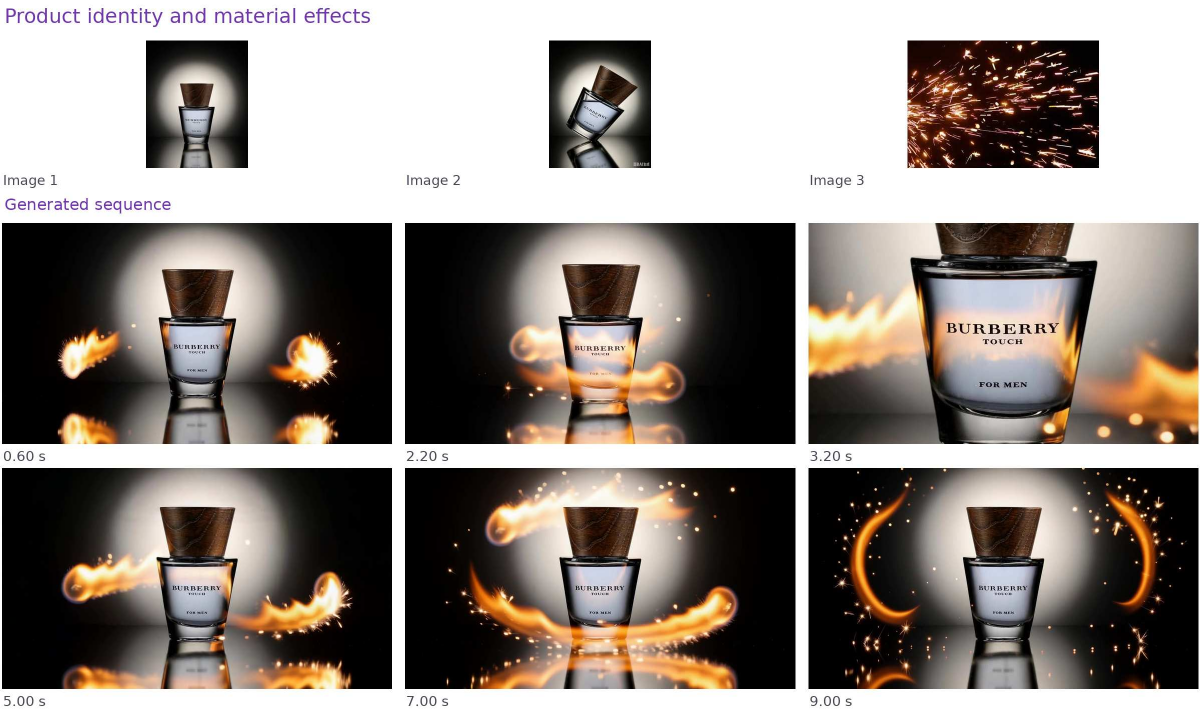}
\caption{\textbf{Product and effect composition.} Two bottle references and one spark reference condition a 10-second presentation.}
\label{selected:fig:product}
\end{figure}

\FloatBarrier

\subsubsection{Motion, Camera and Staging References}
\label{v3:sec:video-references}
A simple greybox video supplies action and shot progression, while one image defines a swordswoman and the moonlit xianxia setting. The result replaces the geometric subject with the specified character and develops the lotus encounter through wide action views and a closer ending. Sampled frames from both the source video and output make the change in visual treatment inspectable. Section~\ref{selected:sec:camera} separately illustrates camera staging and changes in shot scale.

\begin{figure}[!htbp]
\centering
\includegraphics[width=.96\linewidth,height=.37\textheight,keepaspectratio]{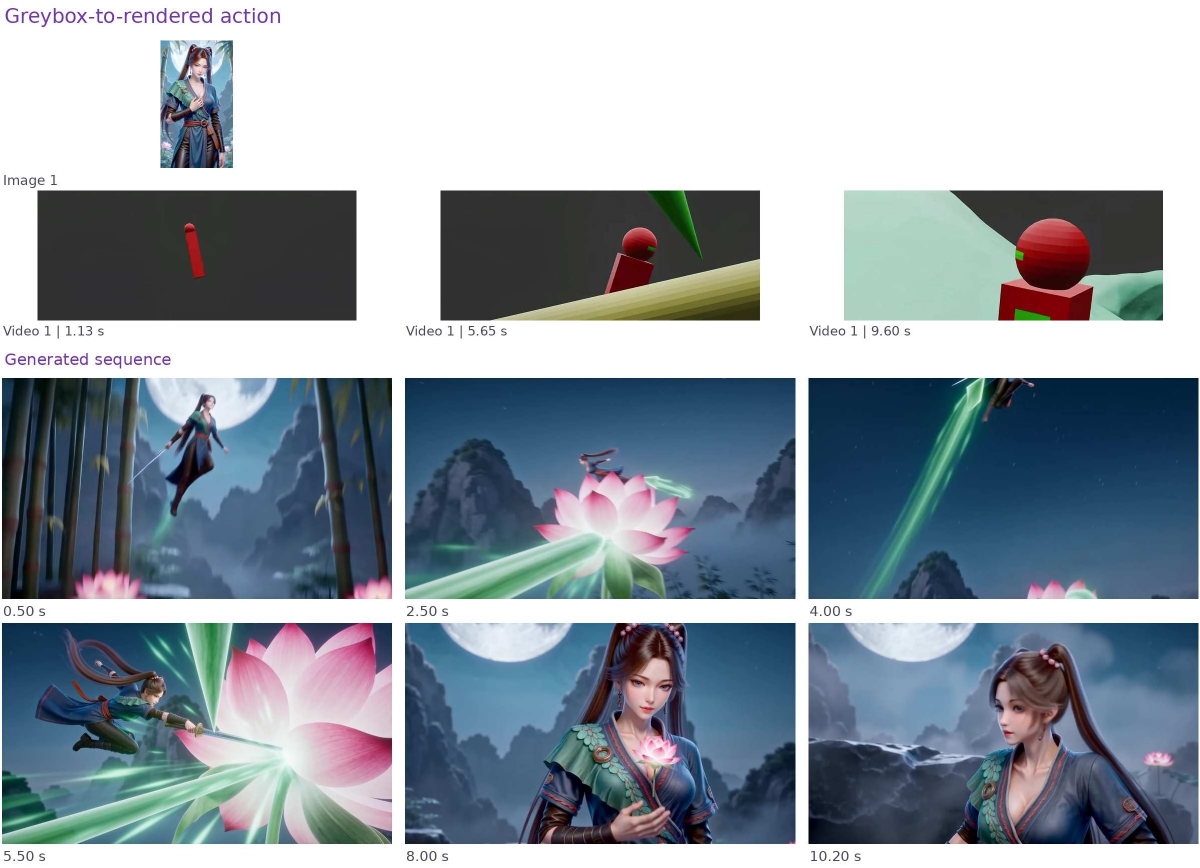}
\caption{\textbf{Greybox action rendered in a new visual setting.} One appearance image, three moments from the source video and six generated moments.}
\label{selected:fig:motion}
\end{figure}
\FloatBarrier

\subsubsection{Reference-Guided Video Editing}

\label{report:sec:editing}

\begin{figure}[htbp]
\centering
\includegraphics[width=\linewidth]{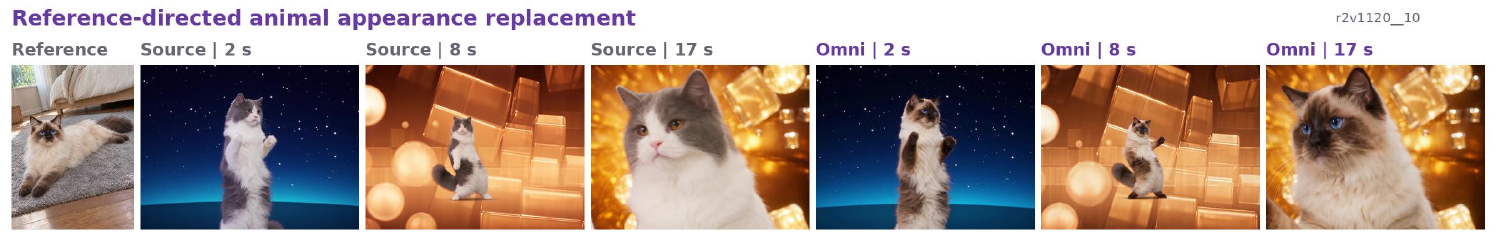}
\caption{\textbf{Reference-directed video editing.} The actual cat reference appears at left, followed by source and generated frames sampled at matching elapsed times. The original editing instruction explicitly requests the animal-appearance replacement.}
\label{v3:fig:editing-curated}
\end{figure}

Video references provide a temporal composition, while image references specify the appearance to introduce into that composition. Figure~\ref{v3:fig:editing-curated} illustrates this relationship with an animal-appearance replacement: the supplied blue-eyed seal-point cat replaces the gray-and-white source cat. Its dark facial mask, cream coat, and blue eyes remain recognizable through changes in shot scale and background.

The reference video and appearance image supply complementary information: an existing presentation and the attributes to change. The paired samples make that transformation visible. They illustrate visual editing; preservation of exact choreography, voice, and audiovisual synchronization requires assessment of the full clips and dedicated measurements.

\FloatBarrier

%% file: sec/showcase_v07/visual.tex
\label{report:sec:creative}
The following examples examine spatial composition, visual style, material appearance, camera staging and physical interaction. The figures present frames at their original output resolution. Time labels identify sampled moments rather than shot boundaries.
\FloatBarrier
\subsubsection{Scene Composition and Cinematic Detail}
A procession crosses a pale teal city toward a monumental spherical structure. Repeated arches and human figures establish scale. The opening doors and the later aerial view expose different levels of the same environment, connecting surface detail with the larger spatial layout.
\begin{figure}[!htbp]
\centering
\includegraphics[width=.98\linewidth]{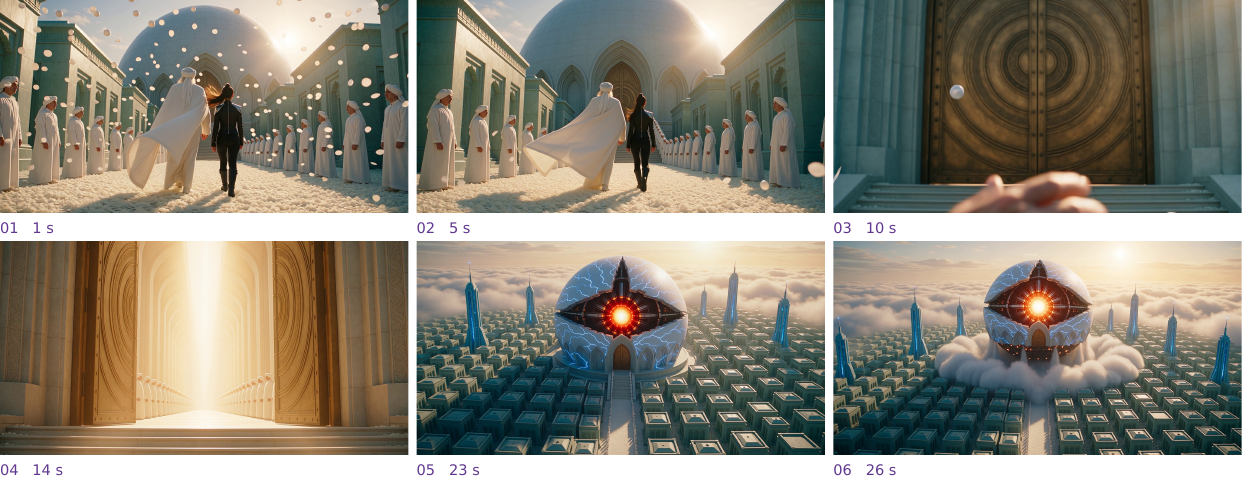}
\caption{\textbf{Architecture across changing scales.} Six moments from a 30-second text-to-video sequence, progressing from a ceremonial avenue to the rising spherical structure.}
\label{selected:fig:composition}
\end{figure}
\FloatBarrier
\subsubsection{Visual Style, Lighting and Material Appearance}
An armored protagonist moves from an art gallery into painted worlds. The sequence contrasts architectural depth, a portrait painting, a star-filled painted sky and a sunlit bedroom. Changes in surface treatment and illumination distinguish the settings while the armor provides a recurring visual cue.
\begin{figure}[!htbp]
\centering
\includegraphics[width=.98\linewidth]{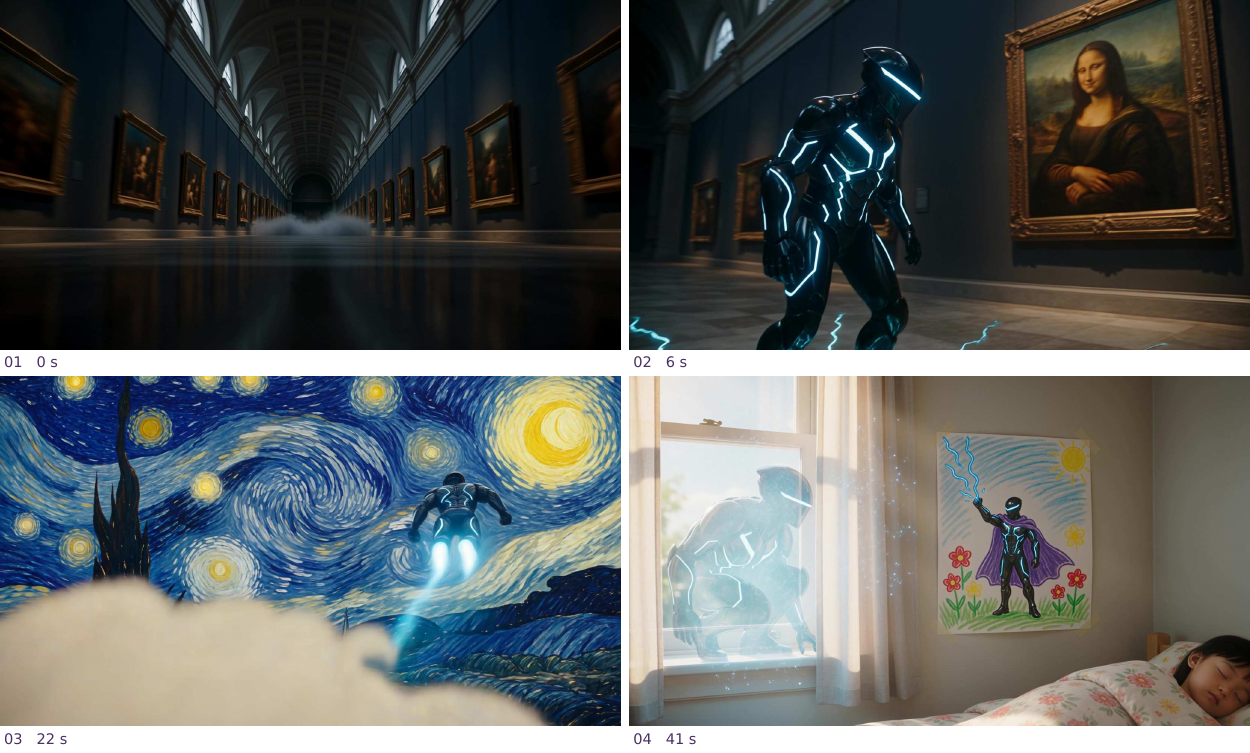}
\caption{\textbf{A journey through contrasting visual worlds.} Four moments from a 45-second generated sequence, spanning a gallery, painted imagery and a domestic interior.}
\label{capability:fig:styles}
\end{figure}
\FloatBarrier
A separate stop-motion-style sequence uses felt creatures in a miniature setting. Visible wool fibers, sculpted surfaces, a wooden tabletop and candlelight establish a tactile appearance. Close views of the characters alternate with wider views of their interaction and the surrounding set.
\begin{figure}[!htbp]
\centering
\includegraphics[width=.98\linewidth]{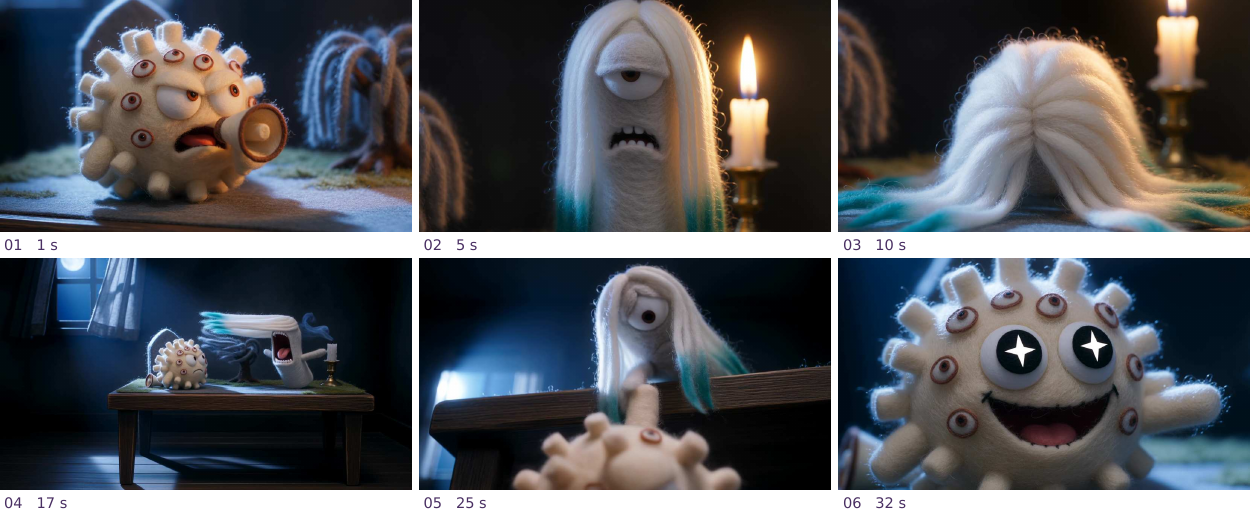}
\caption{\textbf{Felt textures and miniature staging.} Six moments from a 35-second generated sequence. Fibrous materials and warm--cool lighting distinguish the characters and their environment.}
\label{selected:fig:materials}
\end{figure}
\FloatBarrier
\subsubsection{Camera Language and Shot Scale}
\label{selected:sec:camera}
The library sequence stages two characters within a circular hall. A wide view establishes the spiral staircase, while subsequent views follow movement along the steps and bring the characters closer to the camera. The changing framing preserves the staircase and shelving as spatial anchors.
\begin{figure}[!htbp]
\centering
\includegraphics[width=.98\linewidth]{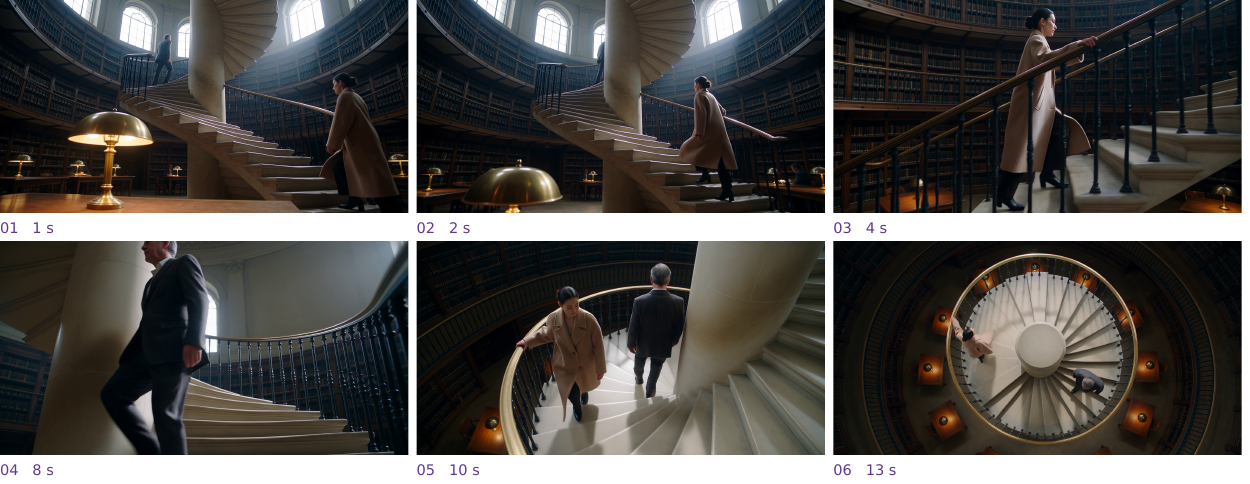}
\caption{\textbf{Camera staging in a layered interior.} Six moments from a 15-second sequence, showing the wide view, character staging and closer framing.}
\label{selected:fig:camera}
\end{figure}
\FloatBarrier
\subsubsection{Physical Interactions and World Understanding}
\label{report:sec:world}
A small character moves through a mechanical workshop filled with oversized gears, springs and moving structures. The sampled sequence follows jumps, a landing between machine parts and subsequent reactions. A second sequence stages a confrontation in a river, using a net, splashing water and changes in the characters' positions to make the interaction visible. These examples illustrate generated action and scene continuity; quantitative physical evaluation is reported separately in Section~\ref{report:sec:eval-physics}.
\begin{figure}[!htbp]
\centering
\includegraphics[width=.98\linewidth]{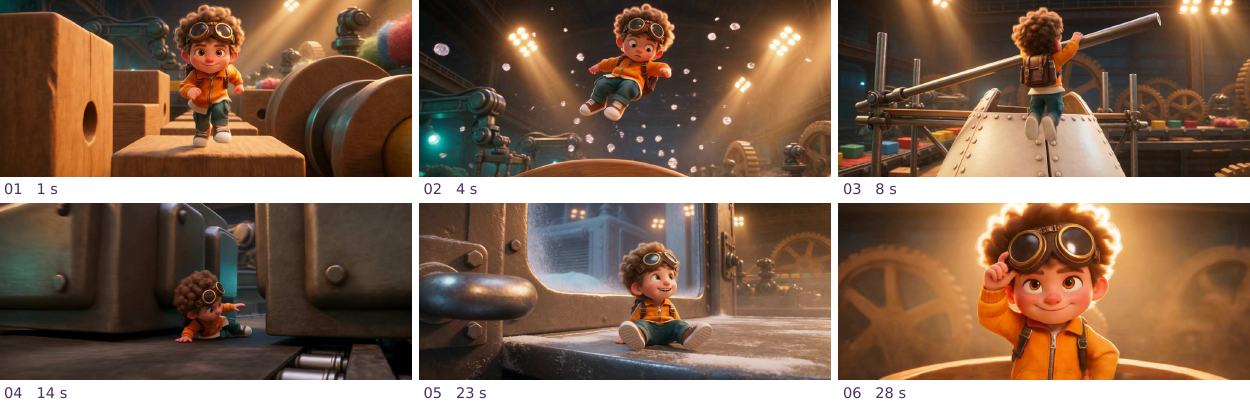}
\caption{\textbf{Action inside a mechanical workshop.} Six moments from a 30-second generated sequence. The character moves among large machine components, with wider views and close reactions showing the progression.}
\label{selected:fig:interaction}
\end{figure}
\FloatBarrier
\begin{figure}[!htbp]
\centering
\includegraphics[width=.98\linewidth]{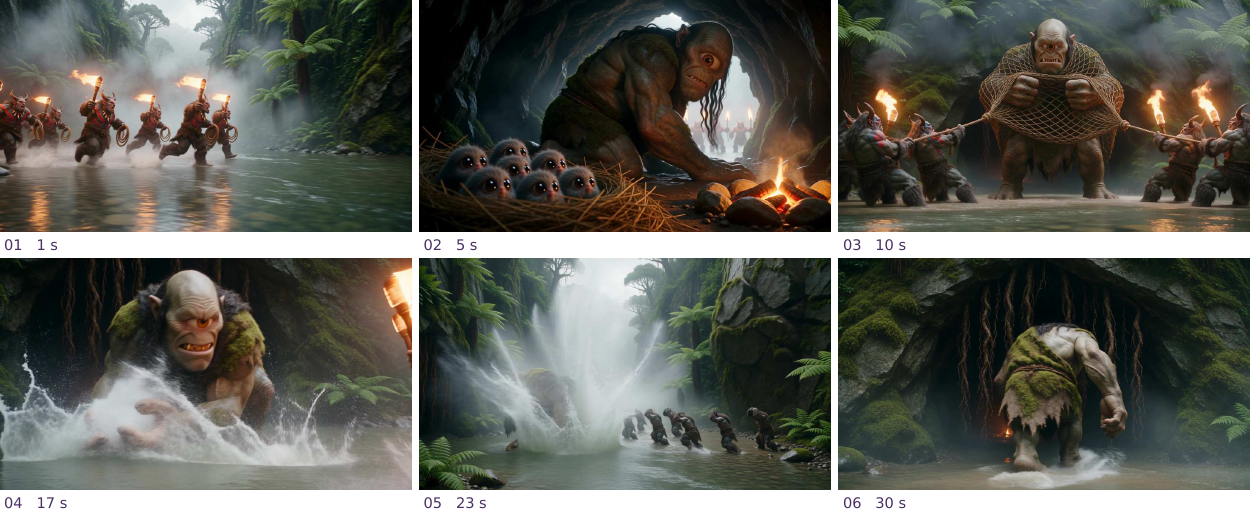}
\caption{\textbf{Character interaction in a river environment.} Six moments from a 35-second generated sequence. The samples show a group approaching, a net around the larger creature, water displaced during the encounter, and its return toward the cave.}
\label{selected:fig:fight}
\end{figure}
\FloatBarrier

%% file: sec/report_discussion.tex
\section{Limitations and Outlook}
\label{sec:discussion}

Complex reference combinations can introduce conflicting requirements, while extended sequences can accumulate deviations in subject identity, scene structure, or object state. Fine text, small product details, crowded interactions, and precise audiovisual alignment remain demanding. Reference-guided editing must also balance the requested change with preservation of the surrounding content. These limitations call for evaluation of complete sequences and source-output pairs, alongside frame-level visual inspection.

Future development will focus on more reliable composition of heterogeneous references, sustained consistency over longer sequences, and finer control of events, speech, and visual details. Broader evaluations across languages, creative domains, and physically grounded interactions will help characterize progress beyond aggregate preference scores.

%% file: sec/author_list_new.tex
\section{Author Contributions}

\begingroup
\rmfamily
\fontsize{10}{12}\selectfont
\setlength{\parindent}{1.5em}
\setlength{\emergencystretch}{2em}

\medskip

\noindent\textbf{Contributors:}
Lionel~Deng\textsuperscript{1,2\,\(\ddagger\)},
Muyuan~Lin\textsuperscript{1\,\(\ddagger\)},
Jason~Chen\textsuperscript{1,2},
Muyao~Chen\textsuperscript{1},
Xiran~Chen\textsuperscript{1},
Yinuo~Chen\textsuperscript{1},
Jingyi~Chi\textsuperscript{1},
Xinyue~Deng\textsuperscript{1},
Yuanshu~Hu\textsuperscript{1},
Henry~Huang\textsuperscript{1,2},
Yuchen~Jia\textsuperscript{1},
Zeyu~Jiang\textsuperscript{1},
Power~Law\textsuperscript{1},
Nan~Li\textsuperscript{1},
Wenxi~Li\textsuperscript{1},
Xiaoyu~Li\textsuperscript{1},
Jack~Lin\textsuperscript{2},
Chengyu~Liu\textsuperscript{1},
Ethan~Liu\textsuperscript{1,2},
Jingyi~Liu\textsuperscript{1},
Xiaoran~Liu\textsuperscript{1},
Yiran~Liu\textsuperscript{1},
Yuanxi~Luo\textsuperscript{1},
Jensen~Ma\textsuperscript{1,2},
Zhixia~Pan\textsuperscript{1},
Zimo~Qu\textsuperscript{1},
Yuchen~Ren\textsuperscript{1},
Limpid~Si\textsuperscript{1,2},
Jasper~Tian\textsuperscript{2},
Ruoxi~Tian\textsuperscript{1},
Chenyu~Wang\textsuperscript{1},
Xuanchen~Wang\textsuperscript{1},
Yiran~Wang\textsuperscript{1},
Chenxi~Xu\textsuperscript{1},
Zimo~Xu\textsuperscript{1},
Yiran~Ye\textsuperscript{1},
Kevin~Zhang\textsuperscript{1,2},
Ryan~Zhang\textsuperscript{1,2},
Zixuan~Zhang\textsuperscript{1},
Jingran~Zhou\textsuperscript{1},
Snow~Yuri\textsuperscript{1\,\(\dagger\)},
Daquan~Zhou\textsuperscript{2\,\(\dagger\ast\)},
Changhu~Wang\textsuperscript{1\,\(\ast\)}.

\medskip

\noindent\textbf{Affiliations:}
\textsuperscript{1}\,PixVerse Research
\qquad
\textsuperscript{2}\,DAGroup, Peking University

\medskip

\noindent\textbf{Author Roles:}
\textsuperscript{\(\ddagger\)}\,Equal Contribution
\qquad
\textsuperscript{\(\dagger\)}\,Project Leader
\qquad
\textsuperscript{\(\ast\)}\,Corresponding Author

\medskip

\endgroup

%% file: sec/report_comparisons.tex
\section{Qualitative Cross-Model Comparisons}
\label{report:sec:comparisons}

The appendix presents selected comparisons of physical plausibility and causal event progression.

\input{sec/report_physics_comparisons}

%% file: sec/report_physics_comparisons.tex
\subsection{Physical Plausibility and Causal Events}
\label{report:sec:physics-comparisons}

The V-Pitfalls categories include finer variations in viewing angle, visibility, release conditions, and the required final state. The eight examples below cover object conservation, support removal, collision, fluid transfer, elastic response, hand--object contact, and occlusion. Top-2, Top-4, and PixVerse-Omni are shown at the same elapsed times within each task, using their evaluated configurations. These selected examples illustrate observable differences in event execution; the aggregate results are reported in Section~\ref{report:sec:eval-physics}.

\begin{figure}[H]
\centering
\includegraphics[width=\linewidth]{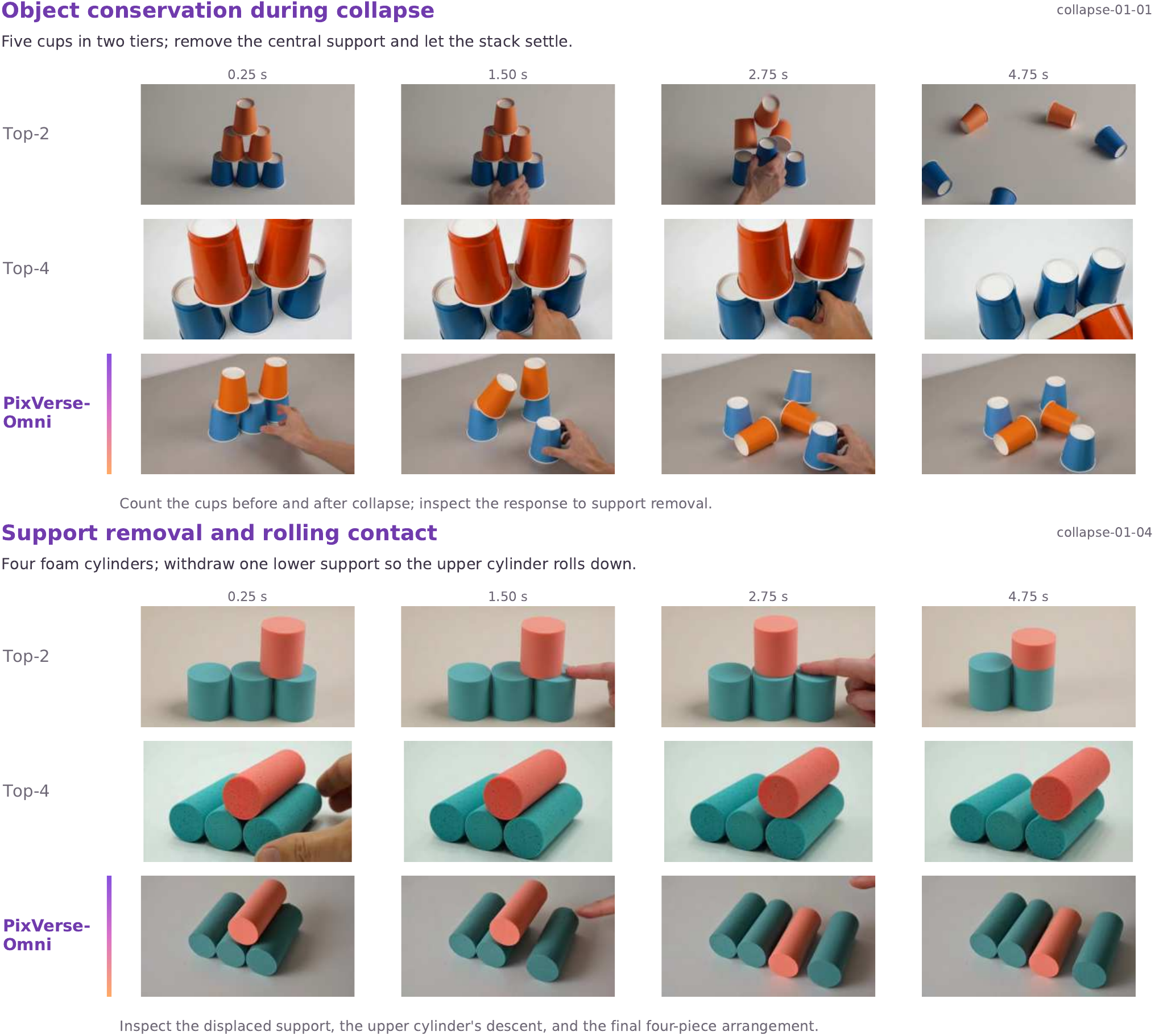}
\caption{\textbf{Object conservation and support removal.} The cup sequence tests the requested five-object arrangement and its collapse after a central support is removed. The foam-cylinder sequence tests whether the upper object rolls into the space left by a withdrawn support. Original-video frames are shown without generative enhancement.}
\label{report:fig:physics-conservation}
\end{figure}

\begin{figure}[H]
\centering
\includegraphics[width=\linewidth]{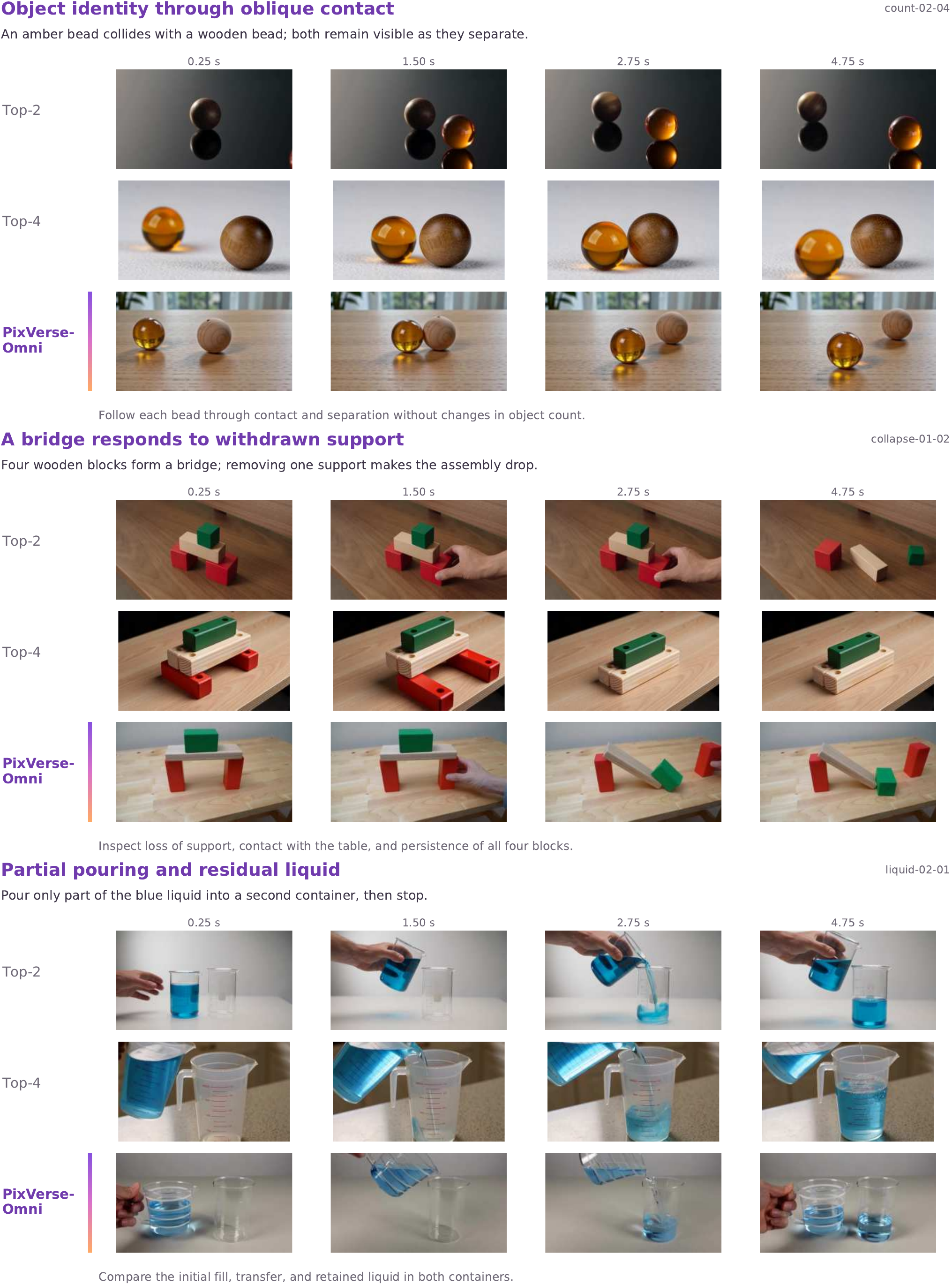}
\caption{\textbf{Contact and changing physical states.} The bead and bridge sequences test contact, separation, and loss of support. Partial pouring tests whether liquid remains in the source container as the receiving container fills.}
\label{report:fig:physics-causality}
\end{figure}

\begin{figure}[H]
\centering
\includegraphics[width=\linewidth]{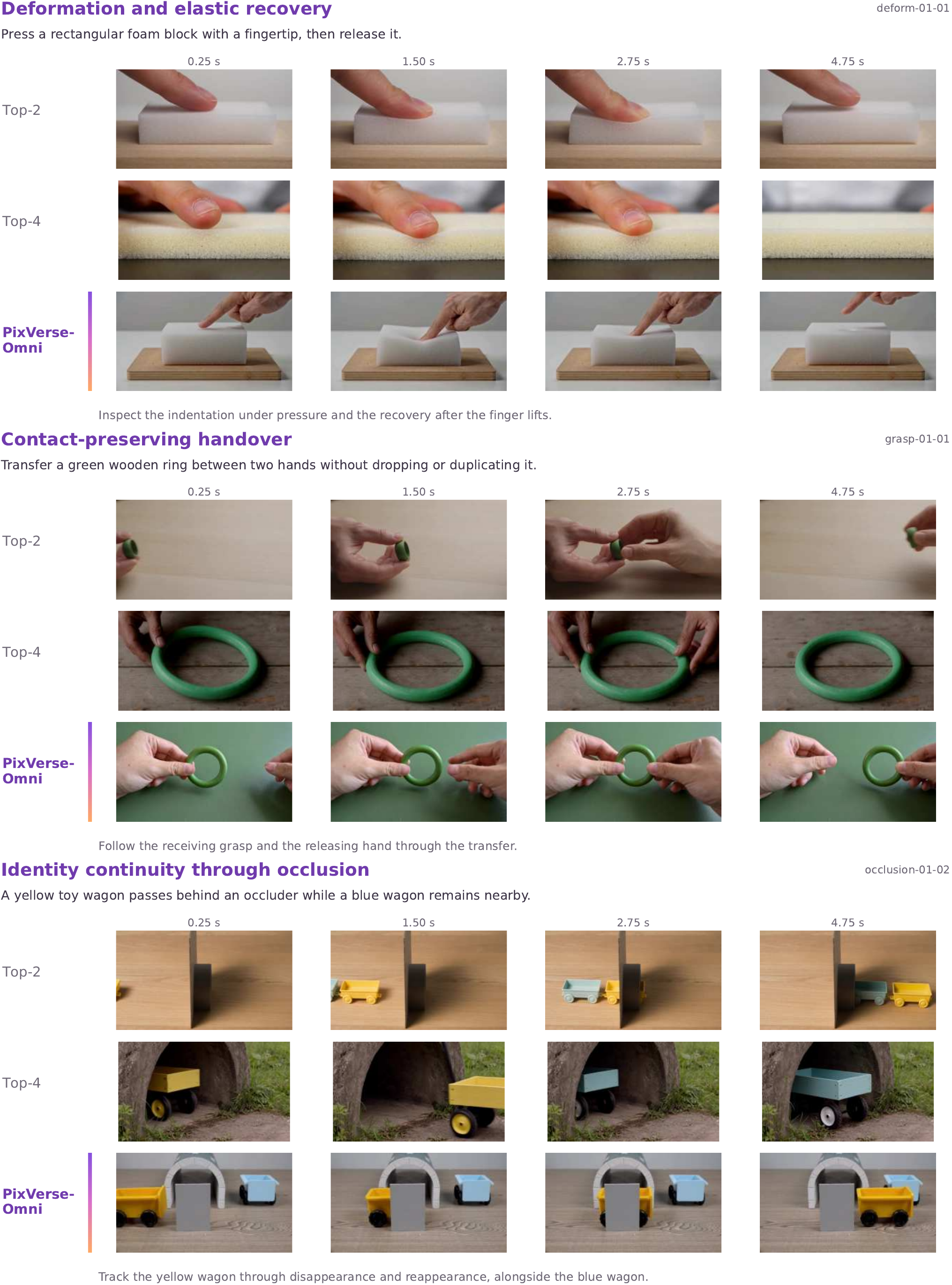}
\caption{\textbf{Material response, handover, and identity continuity.} The examples follow foam deformation and recovery, a ring transferred between hands, and a yellow wagon passing behind an occluder while a blue wagon remains nearby.}
\label{report:fig:physics-continuity}
\end{figure}
\FloatBarrier